\documentclass{article} % For LaTeX2e
\usepackage{environment/iclr2027_conference,times}

\usepackage[utf8]{inputenc} % allow utf-8 input
\usepackage[T1]{fontenc}    % use 8-bit T1 fonts
\usepackage{hyperref}       % hyperlinks
\usepackage{url}            % simple URL typesetting
\usepackage{booktabs}       % professional-quality tables
\usepackage{graphicx}       % figures and \resizebox
\usepackage{amsfonts}       % blackboard math symbols
\usepackage{nicefrac}       % compact symbols for 1/2, etc.
\usepackage{microtype}      % microtypography
\usepackage{xcolor}         % colors

\usepackage{amsmath}
\usepackage{amssymb}
\usepackage{mathtools}
\usepackage{amsthm}
\usepackage{algorithm,algorithmic}
\usepackage[capitalize,noabbrev]{cleveref}
\usepackage{aliascnt}

\theoremstyle{plain}
\newtheorem{theo}{Theorem}[section]

\newaliascnt{prop}{theo}
\newtheorem{prop}[prop]{Proposition}
\aliascntresetthe{prop}

\newaliascnt{lemm}{theo}
\newtheorem{lemm}[lemm]{Lemma}
\aliascntresetthe{lemm}

\newaliascnt{coro}{theo}
\newtheorem{coro}[coro]{Corollary}
\aliascntresetthe{coro}

\theoremstyle{definition}
\newaliascnt{defi}{theo}

\aliascntresetthe{defi}

\newaliascnt{assu}{theo}
\newtheorem{assu}[assu]{Assumption}
\aliascntresetthe{assu}

\newaliascnt{rema}{theo}
\newtheorem{rema}[rema]{Remark}
\aliascntresetthe{rema}

\crefname{theo}{Theorem}{Theorems}
\Crefname{theo}{Theorem}{Theorems}
\crefname{prop}{Proposition}{Propositions}
\Crefname{prop}{Proposition}{Propositions}
\crefname{lemm}{Lemma}{Lemmas}
\Crefname{lemm}{Lemma}{Lemmas}
\crefname{coro}{Corollary}{Corollaries}
\Crefname{coro}{Corollary}{Corollaries}
\crefname{defi}{Definition}{Definitions}
\Crefname{defi}{Definition}{Definitions}
\crefname{assu}{Assumption}{Assumptions}
\Crefname{assu}{Assumption}{Assumptions}
\crefname{rema}{Remark}{Remarks}
\Crefname{rema}{Remark}{Remarks}
\crefname{equation}{}{}
\Crefname{equation}{}{}

\newcommand{\Tr}{\mathrm{Tr}}
\newcommand{\tnorm}[1]{\norm*{#1}_{*}}          % trace norm (sum of |eigenvalues|)
\newcommand{\opnorm}[1]{\norm*{#1}_{\mathrm{op}}} % operator norm

\usepackage[textsize=tiny]{todonotes}

\usepackage{autonum}

\usepackage{physics}
\usepackage{environment/akiyama_command}
\RenewDocumentCommand\norm{s m}{\lVert #2\rVert}

\title{Revisiting the Dimension Dependence\\
of Zeroth-Order Optimization\\
under Hessian Trace-Norm Conditions}

\author{Shunta Akiyama\\
CyberAgent, Inc.\\
\texttt{akiyama\_shunta@cyberagent.co.jp} \\
}

\iclrfinalcopy
\begin{document}

\maketitle
\lhead{Preprint} % override the ICLR camera-ready header set in \maketitle
% !TEX root = ../main.tex
\begin{abstract}
    Zeroth-order (ZO) optimization is broadly applied to high-dimensional problems where gradients are unavailable or costly, yet classical theory predicts rates that scale with the ambient dimension. Recent work replaces the dimension with a spectral quantity of the Hessian but assumes a fixed Hessian or a curvature envelope on a neighborhood or on the whole space. We show that, for the standard two-point Gaussian estimator, a pointwise Hessian trace-norm condition suffices: the sum of the absolute Hessian eigenvalues is bounded by a constant $H$ at every point. Under this condition, we prove convergence to first-order stationary points at rate $\mathcal{O}(H/T)$ for general non-convex objectives and, under the Polyak--\L{}ojasiewicz (PL) condition with constant $\mu$, linear convergence with contraction factor $1-\Theta(\mu/H)$. Both guarantees hold up to explicit error terms for finite-difference bias and oracle noise. A ``Twisted Valley'' function whose principal curvature direction tilts toward each of $d-2$ coordinate axes in turn satisfies the condition with constants independent of the dimension, whereas the envelope analyses of prior work pay a factor of the dimension on it, in the trace of the envelope or in the step size. On the Twisted Valley, the Gaussian estimator reduces the optimality gap at similar rates across dimensions. In forward-only adaptation of a CNN and a Vision Transformer, its training loss after $4000$ queries varies little with the trainable dimension.
\end{abstract}

% !TEX root = ../main.tex
\section{Introduction}

Zeroth-order (ZO) optimization, which relies solely on function values to estimate descent directions, is widely used in machine learning.
Its applications include black-box adversarial attacks on deep neural networks \citep{chen2017zoo,ye2025hessian}, reinforcement learning \citep{salimans2017evolution}, and hyperparameter tuning \citep{snoek2012practical}.
More recently, ZO methods such as MeZO \citep{malladi2023fine} have been used to fine-tune large language models with forward passes only, which reduces the memory footprint of optimizing billion-parameter models.

Despite this practical success, the theoretical understanding of ZO optimization in high dimensions remains incomplete.
Classical bounds scale linearly with the ambient dimension $d$, giving an $\mathcal{O}(d)$ query complexity \citep{nesterov2017random, duchi2015optimal}.
Taken literally, this dependence would make ZO optimization of modern models prohibitively slow, a prediction that the efficiency observed in practice suggests is too pessimistic.

To resolve this discrepancy, recent analyses have introduced notions of effective dimension or weak dimension dependence.
\citet{yue2023zeroth} showed that for convex quadratics the convergence rate is governed by the eigenvalues of the Hessian rather than by $d$, and the analyses of MeZO \citep{malladi2023fine} and DPZero \citep{zhang2024dpzero} replace $d$ by the effective rank of a Hessian envelope.
These analyses, however, rely on convexity or on a single matrix that dominates the Hessian everywhere or on a neighborhood of each iterate, a curvature envelope.
This leaves open the non-convex case in which the curvature is concentrated on few directions at every point but these directions change along the optimization trajectory.

A natural question is whether this reliance on an envelope stems from a property of the algorithm or from its analysis.
Since the two-point Gaussian estimator draws isotropic directions and refers to no basis, nothing in its update favors aligned curvature directions.
An envelope, in contrast, cannot follow a change of the curvature directions: when the principal curvature direction changes as the parameters move, it must cover every direction met in the neighborhood.
Its trace therefore grows with the number of these directions.
This suggests that the envelope is needed by the analysis rather than by the algorithm, and we ask whether the Gaussian estimator can be analyzed without an envelope.

We answer this question affirmatively for the standard two-point Gaussian estimator (ZO-Gauss): with exact or noisy function values, its descent is governed by a pointwise bound $H$ on the sum of the absolute Hessian eigenvalues, that is, on the trace norm of the Hessian, rather than by the ambient dimension.
For general non-convex objectives, we establish convergence to first-order stationary points at rate $\mathcal{O}(H/T)$, and when the objective additionally satisfies the Polyak--\L{}ojasiewicz (PL) condition, the same descent inequality yields linear convergence with contraction factor $1-\Theta(\mu/H)$.
Since the trace-norm bound $H$ is imposed at each point separately, it requires no envelope and lets the dominant curvature directions change freely along the trajectory.

Our contributions are as follows.

\begin{itemize}
    \item We prove that, under a pointwise bound $H$ on the sum of the absolute Hessian eigenvalues, the standard two-point Gaussian estimator with exact or noisy function values converges to stationary points and, under the PL condition, linearly, with an iteration complexity that depends on the dimension only through $H$.
    \item We introduce the Twisted Valley, a nonconvex PL objective that satisfies our condition with constants independent of the dimension while its principal curvature direction tilts toward each of $d-2$ coordinate axes in turn, and on which the envelope analyses of prior work pay a factor of $d$, in the trace of the envelope or in the step size.
    \item We illustrate the theory numerically: on the Twisted Valley, ZO-Gauss tracks the rotating valley at a rate independent of $d$ up to $d=50000$, and in the forward-only adaptation of a CNN and a small Vision Transformer, the Hessian has a trace norm far below $d$ times its operator norm.
\end{itemize}

\section{Related Work} \label{sec:related_work}

\paragraph{Random subspace and projection methods.}
Random subspace and projection methods \citep{berglund2022zeroth,cartis2023scalable,kozak2023zeroth,roberts2023direct,nozawa2025zeroth} restrict each step to a low-dimensional subspace and require choosing a subspace distribution.
Rates in the subspace dimension typically rely on convexity, local assumptions, or model-based conditions.
\citet{ma2025revisiting} instead optimize the perturbation distribution for minimum asymptotic variance.
The isotropic Gaussian estimator studied here selects no subspace, and our question is how the curvature of the objective function enters its rate, including when the active subspace rotates along the optimization path.

\paragraph{Curvature conditions in zeroth-order analyses.}
The spectral quantity behind our condition is not new: the effective dimension $\mathrm{ED}_1$ of \citet{yue2023zeroth}, the supremum of the trace norm of the Hessian over $x$, is the constant $H$ of our condition.
They showed for convex quadratics that the two-point Gaussian method is governed by $\mathrm{ED}_1$ rather than by $d$, and accelerated it with a heavy-ball scheme.
For non-quadratic functions, they additionally assumed a Lipschitz continuous Hessian and used methods based on cubic regularization, whose complexity retains a term linear in $d$.
For convex quadratics, \citet{ye2025unified} likewise obtained a query complexity governed by the trace of the Hessian rather than by $d$, using oblivious randomized sketching.
The analyses of MeZO \citep{malladi2023fine} and DPZero \citep{zhang2024dpzero} bound the Hessian by a low-trace envelope, one-sided on a ball around the iterate for MeZO and two-sided on the whole space for DPZero (\cref{subsec:envelope_comparison}).
HiZOO \citep{zhao2025second} and ZO-SAH \citep{kim2025subspace} use diagonal or subspace Hessian estimates.
Another line of work exploits sparsity of the gradient or of the objective in high dimensions \citep{wang2018stochastic,cai2022zeroth,balasubramanian2022zeroth}, or of the fine-tuned parameters of language models \citep{guo2025zeroth}.
Our condition involves no sparsity and is invariant under orthogonal changes of coordinates.
We analyze the standard, unpreconditioned two-point method beyond quadratics under the pointwise condition alone, which requires no envelope, admits indefinite Hessians, and yields both non-convex stationarity and PL convergence.
The difficulty lies in the descent inequality.
Beyond the quadratics analyzed by \citet{yue2023zeroth}, the Hessian enters it at points that depend on the random direction, and bounding it there by its operator norm, as in the classical analysis \citep{nesterov2017random}, would cost a factor of $d$.
We avoid this factor by bounding the bias of the Gaussian-smoothed gradient and using a bound along rays that follows from the Gaussian Poincar\'e inequality and an integrated Bochner identity for the Ornstein--Uhlenbeck operator.

\paragraph{PL geometry, implicit bias, and low-rank structure.}
The PL condition is a standard relaxation of strong convexity \citep{karimi2016linear}.
Zeroth-order rates under PL \citep{gasnikov2024highly} retain explicit factors of $d$, whereas our contraction factor depends on $H/\mu$ alone.
This is in line with rates that depend on a latent dimension \citep{golovin2020gradientless} and with evidence that ZO methods find flat minima \citep{zhang2025zeroth}.

% !TEX root = ../main.tex
\section{Preliminaries} \label{sec:preliminaries}
This section fixes the notation, introduces the algorithm, and states the curvature condition used in \cref{sec:main_results}: a pointwise bound on the sum of the absolute eigenvalues of the Hessian.

\paragraph{Notation.}
For $x\in\setR[d]$, $\norm*{x}$ denotes the Euclidean norm, $I_d$ denotes the $d$-dimensional identity matrix, and $e_1,\dots,e_d$ denote the standard basis vectors of $\setR[d]$.
For a symmetric matrix $B\in\setR[d\times d]$ with eigenvalues $\lambda_1(B),\dots,\lambda_d(B)$, we write $\opnorm{B}\coloneqq\max_i\abs{\lambda_i(B)}$ for the operator norm and $\fronorm*{B}$ for the Frobenius norm.
For symmetric $A$ and $B$, $A\preceq B$ means that $B-A$ is positive semidefinite.

\subsection{Problem Setting and Algorithm}
\label{subsec:method}
We consider the unconstrained minimization problem
\begin{align}
    \min_{x \in \mathbb{R}^d} f(x),
\end{align}
where $f: \mathbb{R}^d \to \mathbb{R}$ is twice continuously differentiable, in the zeroth-order setting: the gradient $\nabla f(x)$ is inaccessible, and the optimizer can only query function values of $f$, possibly corrupted by noise.

\paragraph{Two-point Gaussian estimator.}
At iteration $t$, given the current iterate $x_t$, we sample a direction $u_t\sim\mathcal{N}(0,I_d)$, query the values $y_t^\pm$ of $f$ at $x_t\pm\nu u_t$, and update
\begin{align} \label{eq:update_rule}
    x_{t+1} = x_t - h_t\tilde D_tu_t,
    \qquad
    \tilde D_t\coloneqq\frac{y_t^+-y_t^-}{2\nu},
\end{align}
where $\nu > 0$ is the smoothing parameter (or finite-difference radius) and $h_t > 0$ is the step size.
The resulting procedure, ZO-Gauss, is summarized in \cref{alg:zo_gd}.
With exact function values, $y_t^\pm=f(x_t\pm\nu u_t)$ and $\tilde D_t$ is the central finite difference
\begin{align} \label{eq:estimator}
     D_\nu f(x;u) \coloneqq \frac{f(x + \nu u) - f(x - \nu u)}{2\nu}
\end{align}
at $(x_t,u_t)$.
Then $D_\nu f(x_t;u_t)u_t$ is the Gaussian-smoothing estimator of \citet{nesterov2017random}, whose expectation over $u_t$ is the gradient of the smoothed objective $x\mapsto\mathbb{E}_{u}\sbra*{f(x+\nu u)}$.

\begin{algorithm}[t]
   \caption{Zeroth-Order Gradient Descent with Two-Point Gaussian Estimator (ZO-Gauss)}
   \label{alg:zo_gd}
\begin{algorithmic}[1]
   \REQUIRE Initial iterate $x_0 \in \mathbb{R}^d$, step sizes $\{h_t\}_{t=0}^{T-1}$, smoothing parameter $\nu > 0$, iteration limit $T$.
   \ENSURE Final iterate $x_T$.
   \FOR{$t=0, 1, \dots, T-1$}
       \STATE Sample $u_t \sim \mathcal{N}(0, I_d)$
       \STATE Query the values $y_t^\pm$ of $f$ at $x_t\pm\nu u_t$
       \STATE $x_{t+1} = x_t - h_t\frac{y_t^+-y_t^-}{2\nu}u_t$
   \ENDFOR
\end{algorithmic}
\end{algorithm}

\subsection{Assumptions}\label{subsec:setup}

We now state the standing assumptions: the usual requirement that the problem be well posed, the curvature condition announced at the beginning of this section, and a condition on the noise in the function values.

\begin{assu}[Lower-boundedness] \label{ass:lowerbounded}
    $f$ is bounded from below, that is, $f^*\coloneqq \inf_x f(x) > -\infty$.
\end{assu}

Our main curvature condition bounds the spectrum of the Hessian one point at a time.

\begin{assu}[Pointwise spectral condition] \label{ass:pointwise}
    There exists a constant $H>0$ such that the sum of the absolute eigenvalues of the Hessian satisfies
    \begin{align}\label{eq:pointwise_trace_norm}
        \tnorm{\nabla^2 f(x)}\coloneqq\sum_{i=1}^d\abs{\lambda_i(\nabla^2 f(x))}\le H,
        \qquad \forall x\in\mathbb{R}^d.
    \end{align}
\end{assu}

The left-hand side of \eqref{eq:pointwise_trace_norm} is the trace norm of $\nabla^2f(x)$, which satisfies $\opnorm{B}\le\fronorm*{B}\le\tnorm{B}$ and $\abs{\Tr(B)}\le\tnorm{B}$ for every symmetric $B$, with $\tnorm{B}=\Tr(B)$ when $B\succeq0$.
Hence \cref{ass:pointwise} implies global $H$-smoothness, $\opnorm{\nabla^2 f(x)}\le H$, whereas an $L$-smooth function satisfies \eqref{eq:pointwise_trace_norm} only with $H=dL$ in general.
By contrast, the constant $H$ stays bounded independently of $d$ whenever the curvature is concentrated on a few directions at every point.
Notably, our pointwise bound allows the dominant curvature directions to vary from point to point, while the analyses of MeZO \citep{malladi2023fine} and DPZero \citep{zhang2024dpzero} rely on local and global Hessian envelopes, respectively.
In \cref{subsec:envelope_comparison}, we show how these envelopes affect the dimension dependence on the Twisted Valley.
The quantity $\sup_x\tnorm{\nabla^2f(x)}$ is the effective dimension $\mathrm{ED}_1$ of \citet{yue2023zeroth}.
In this terminology, \cref{ass:pointwise} states that $\mathrm{ED}_1\le H$.

In most applications the values of $f$ are available only up to noise, and we allow each of the two evaluations of the finite difference to be perturbed.
The following condition describes this noise.

\begin{assu}[Noisy function values] \label{ass:noise}
    At iteration $t$, the two queried values are $y_t^\pm=f(x_t\pm\nu u_t)+\varepsilon_t^\pm$.
    Then $\tilde D_t=D_\nu f(x_t;u_t)+e_t/\nu$ in \eqref{eq:update_rule} with $e_t\coloneqq\frac12(\varepsilon_t^+-\varepsilon_t^-)$.
    Let $\mathcal{F}_t$ denote the history before $u_t$ is sampled.
    There is a constant $\sigma\ge0$ such that, for every $t$,
    \begin{align}\label{eq:noise}
        \mathbb{E}\sbra*{e_t\mid\mathcal{F}_t,u_t}=0,
        \qquad
        \mathbb{E}\sbra*{e_t^6\mid\mathcal{F}_t}\le\sigma^6 .
    \end{align}
\end{assu}

The first condition in \eqref{eq:noise} states that the error of the finite difference has mean zero.
The second condition bounds its tail uniformly over the iterates.
The proof needs a moment of order higher than four, and we fix the order six, the smallest even order above four, which keeps the constants explicit.

% !TEX root = ../main.tex
\section{Convergence Analysis} \label{sec:main_results}

In this section, we analyze \cref{alg:zo_gd} under the setting of \cref{sec:preliminaries}.
\cref{thm:stationary_convergence} establishes convergence to first-order stationary points for general non-convex objectives, \cref{thm:main_convergence} establishes linear convergence under the PL condition, and \cref{cor:complexity} derives the resulting iteration complexities, in which the ambient dimension $d$ enters only through the constant $H$ of \cref{ass:pointwise}.
Proofs are deferred to \cref{sec:mainproof}.

Our first main result concerns convergence to first-order stationary points for general non-convex objectives.

\begin{theo}[Convergence to stationary points]\label{thm:stationary_convergence}
    Suppose \cref{ass:lowerbounded,ass:pointwise,ass:noise} hold, let $\nu>0$ and $h_t=h\in(0,\frac{1}{100H}]$ for every $t$, and let $\{x_t\}_{t\ge0}$ be generated by \cref{alg:zo_gd}.
    Then
    \begin{align}\label{eq:stationary_convergence_pointwise}
        \min_{0\le t<T}~\mathbb{E}\sbra*{\norm*{\nabla f(x_t)}^2}
        \le \frac{2\paren*{f(x_0)-f^*}}{hT}+78\nu^2H^2+56Hh\frac{\sigma^2}{\nu^2}.
    \end{align}
\end{theo}

The first term is of order $\mathcal{O}(H/T)$ and equals $200H(f(x_0)-f^*)/T$ at the largest admissible step size.
Classical analyses of the two-point estimator give $\mathcal{O}(dL/T)$ with $L\coloneqq\sup_x\opnorm{\nabla^2f(x)}$, that is, $d$ times the rate $\mathcal{O}(L/T)$ of first-order gradient descent.
Since $L\le H\le dL$, our bound replaces this factor $d$ by the effective rank $H/L$ of the Hessian.
The second term is the finite-difference bias and the third the contribution of the noise; neither depends on $d$ except through $H$.
Since $\nu$ is an algorithmic parameter, the bias can be made smaller than any target accuracy $\epsilon$ with $\nu=\mathcal{O}(\sqrt{\epsilon}/H)$ without affecting the number of function evaluations, and the noise term is then made small by the step size.

We next show that the stationarity guarantee sharpens to linear convergence under the Polyak--\L{}ojasiewicz condition, which we recall first.

\begin{assu}[Polyak--\L{}ojasiewicz condition] \label{ass:pl}
    There exists $\mu>0$ such that, for all $x\in\mathbb{R}^d$,
    \begin{align}
        \label{eq:pl}
        f(x) - f^* \le \frac{1}{2\mu} \|\nabla f(x)\|^2.
    \end{align}
\end{assu}

The PL condition does not require convexity and admits multiple global minimizers.
In particular, it is compatible with singular and indefinite Hessians.

\begin{theo}[Linear convergence under the PL condition] \label{thm:main_convergence}
    Suppose \cref{ass:lowerbounded,ass:pointwise,ass:noise} and the PL condition (\cref{ass:pl}) hold, let $\nu>0$ and $h_t=h\in(0,\frac{1}{100H}]$ for every $t$, and let $\{x_t\}_{t\ge0}$ be generated by \cref{alg:zo_gd}.
    Then
    \begin{align}\label{eq:main_recurrence_pointwise}
        \mathbb{E}\sbra*{f(x_{t})-f^*}
        \le \paren*{1 - \mu h}^t \paren*{f(x_0) - f^*}
        + \frac1\mu\paren*{39\nu^2H^2+28Hh\frac{\sigma^2}{\nu^2}}.
    \end{align}
\end{theo}

Choosing the step size and the finite-difference radius in these bounds gives the following iteration complexities; each iteration uses two function evaluations.

\begin{coro}[Iteration complexity] \label{cor:complexity}
    Let $\Delta\coloneqq f(x_0)-f^*$ and $\epsilon>0$.
    \begin{enumerate}
        \item[(i)] Under the assumptions of \cref{thm:stationary_convergence}, the choices $\nu^2=\frac{\epsilon}{312H^2}$ and $h=\min\bigl\{\frac{1}{100H},\frac{\epsilon^2}{8\cdot10^4H^3\sigma^2}\bigr\}$\footnote{Here and in (ii), if $\sigma=0$, the second term in the minimum is read as $+\infty$, giving $h=\frac{1}{100H}$.} give $\min_{0\le t<T}\mathbb{E}\sbra*{\norm*{\nabla f(x_t)}^2}\le\epsilon$ for all $T\ge\frac{4\Delta}{h\epsilon}$, that is, after
        \begin{align}
            T=\mathcal{O}\paren*{\frac{H\Delta}{\epsilon}\paren*{1+\frac{H^2\sigma^2}{\epsilon^2}}}
        \end{align}
        iterations.
        \item[(ii)] Under the assumptions of \cref{thm:main_convergence}, the choices $\nu^2=\frac{\mu\epsilon}{156H^2}$ and $h=\min\bigl\{\frac{1}{100H},\frac{\mu^2\epsilon^2}{2\cdot10^4H^3\sigma^2}\bigr\}$ give $\mathbb{E}\sbra*{f(x_T)-f^*}\le\epsilon$ for all $T\ge\frac{1}{\mu h}\log\frac{2\Delta}{\epsilon}$, that is, after
        \begin{align}
            T=\mathcal{O}\paren*{\frac{H}{\mu}\paren*{1+\frac{H^2\sigma^2}{\mu^2\epsilon^2}}\log\frac{\Delta}{\epsilon}}
        \end{align}
        iterations.
    \end{enumerate}
\end{coro}

With exact function values, $\sigma=0$, the iteration counts reduce to $\mathcal{O}(H\Delta/\epsilon)$ and $\mathcal{O}(\frac{H}{\mu}\log\frac{\Delta}{\epsilon})$, those of gradient descent with the smoothness constant replaced by $H$.
Noise adds the factor $1+H^2\sigma^2/\epsilon^2$ or $1+H^2\sigma^2/(\mu^2\epsilon^2)$, which comes from the smaller step size needed to control the noise term, while the choice of $\nu$ is independent of $\sigma$.

\begin{rema}[Dependence on the dimension] \label{rem:dimension}
    The iteration counts in \cref{cor:complexity}, and the choices of $h$ and $\nu$, depend on $d$ only through $H$, whereas classical analyses of the two-point Gaussian estimator carry a factor of $d$ \citep{nesterov2017random,ghadimi2013stochastic}.
    For a quadratic $\frac12x^\top Ax$ with $A\succeq0$, $H=\Tr(A)$ and $H/\mu\ge d$ whenever $A$ has full rank.
    We therefore claim no dimension-free behavior for full-dimensional curvature.
\end{rema}

\begin{rema}[Comparison with \citet{yue2023zeroth}] \label{rem:comparison_yue}
    The constant $H$ of \cref{ass:pointwise} was proposed by \citet{yue2023zeroth} as the effective dimension $\mathrm{ED}_1$.
    They analyze the two-point method only for quadratics, strongly or weakly convex, and state that the analysis extends to varying Hessians with a uniform upper bound.
    Such a bound, a matrix $A$ with $\nabla^2f(x)\preceq A$ for every $x$, is a global envelope in the sense of \cref{subsec:envelope_comparison}, and on the Twisted Valley its trace grows linearly in $d$ by \cref{prop:no_envelope}(i).
    Our analysis requires no such bound.
    For non-quadratic convex objectives and for second-order stationary points of non-convex objectives, they use methods based on cubic regularization with a subroutine of $d$ coordinate differences, whose complexities contain terms linear in $d$ of lower order in $\epsilon$.
    \Cref{thm:stationary_convergence,thm:main_convergence} show that $\mathrm{ED}_1$ alone governs the standard two-point method beyond quadratics, with no term linear in $d$ and without a Lipschitz continuous Hessian.
    The difficulty beyond quadratics is that the Hessian enters the descent at points that depend on the random direction, and the proof outline below explains how we bound these terms by $H$.
\end{rema}

\paragraph{Proof outline.}
Condition on $\mathcal{F}_t$ and write $q_t\coloneqq\nabla f(x_t)^\top u_t$. Let $\Phi(z)\coloneqq f(x_t+z)-f(x_t)-\nabla f(x_t)^\top z$ be the remainder in the first-order Taylor expansion of $f$ at $x_t$.
Using $\mathbb{E}\sbra*{e_t\mid\mathcal{F}_t,u_t}=0$ from \eqref{eq:noise} gives
\begin{align}\label{eq:outline_descent}
    \mathbb{E}\sbra*{f(x_{t+1})-f(x_t)}
    = -h\norm*{\nabla f(x_t)}^2
       -h\mathbb{E}\sbra*{q_t\paren*{D_\nu f(x_t;u_t)-q_t}}+\mathbb{E}\sbra*{\Phi(-h\tilde D_t u_t)}.
\end{align}
We bound the last two terms using the Hessian trace-norm bound $H$.
For the cross term, Gaussian integration by parts gives the inner product of $\nabla f(x_t)$ with the bias of the Gaussian-smoothed gradient.
Integrating over the smoothing radius yields
\[
    \mathbb{E}\sbra*{q_t\paren*{D_\nu f(x_t;u_t)-q_t}}
    =\int_0^\nu\mathbb{E}\sbra*{q_t\,\Tr\nabla^2 f(x_t+s u_t)}\,ds .
\]
Since $\abs{\Tr\nabla^2 f}\le H$, the absolute value is at most $\nu H\,\mathbb{E}|q_t|=\sqrt{2/\pi}\,\nu H\norm*{\nabla f(x_t)}$.

For the Taylor remainder, the pointwise estimate $\abs{\Phi(z)}\le\frac{H}{2}\norm*{z}^2$ introduces a dimension factor even for the idealized step $z=-hq_tu_t$, since $\mathbb{E}\sbra*{q_t^2\norm*{u_t}^2}=(d+2)\norm*{\nabla f(x_t)}^2$.
In our proof, we bound $\mathbb{E}\sbra*{\abs{\Phi(-h\tilde D_t u_t)}}$ directly by integrating the derivative of $\Phi(\tau u_t)$ from $\tau=0$ to $\tau=-h\tilde D_t$.
We first bound the derivative $u_t^\top\nabla\Phi(\tau u_t)$ at each fixed $\tau$.
An integrated Bochner identity \citep{bakry2014analysis} reduces this step to bounding $\mathbb{E}\sbra*{\norm*{\nabla\Phi(\tau u_t)}^2}$ using $H$ (\cref{lem:ray}).

For simplicity, we consider the case $\tau=1$.
The variance of $\nabla\Phi(u_t)$ can be bounded by $H^2$ using the Gaussian Poincar\'e inequality.
It remains to bound the mean $m=\mathbb{E}\sbra*{\nabla\Phi(u_t)}$.
For $m\ne0$, Gaussian integration by parts gives $\norm*{m}=\mathbb{E}\sbra*{(v^\top u_t)\Phi(u_t)}$, where $v=m/\norm*{m}$.
We use \emph{symmetrization} to bound this expectation independently of $d$. Rotating the component of $u_t$ perpendicular to $v$ preserves both its Gaussian law and the weight $v^\top u_t$. We can therefore replace $\Phi$ in the expectation by $\bar\Phi_v$, its average over these rotations.
For $d\ge3$, $\bar\Phi_v$ has $d-2$ equal tangential curvatures, each bounded in magnitude by $H/(d-2)$.
Decomposing $u_t=(v^\top u_t)v+u_\perp$ with $u_\perp\perp v$, we obtain
\[
    \abs{\bar\Phi_v(u_t)}\le\frac{H}{2}(v^\top u_t)^2+\frac{H}{2(d-2)}\norm*{u_\perp}^2.
\]
Since $\mathbb{E}\norm*{u_\perp}^2=\mathbb{E}\norm*{u_t}^2-\mathbb{E}(v^\top u_t)^2=d-1$, the expectation of the second term equals $\frac{H(d-1)}{2(d-2)}\le H$.
Independence of $u_\perp$ and the standard Gaussian weight $v^\top u_t$ then gives $\norm*{m}=\mathcal{O}(H)$ (\cref{lem:sym,lem:sym_expectation,lem:poincare}).

% !TEX root = ../main.tex
\section{Twisted Valley: A Canonical Rotating Landscape} \label{sec:application}

\begin{figure}[t]
    \centering
    \includegraphics[width=\linewidth]{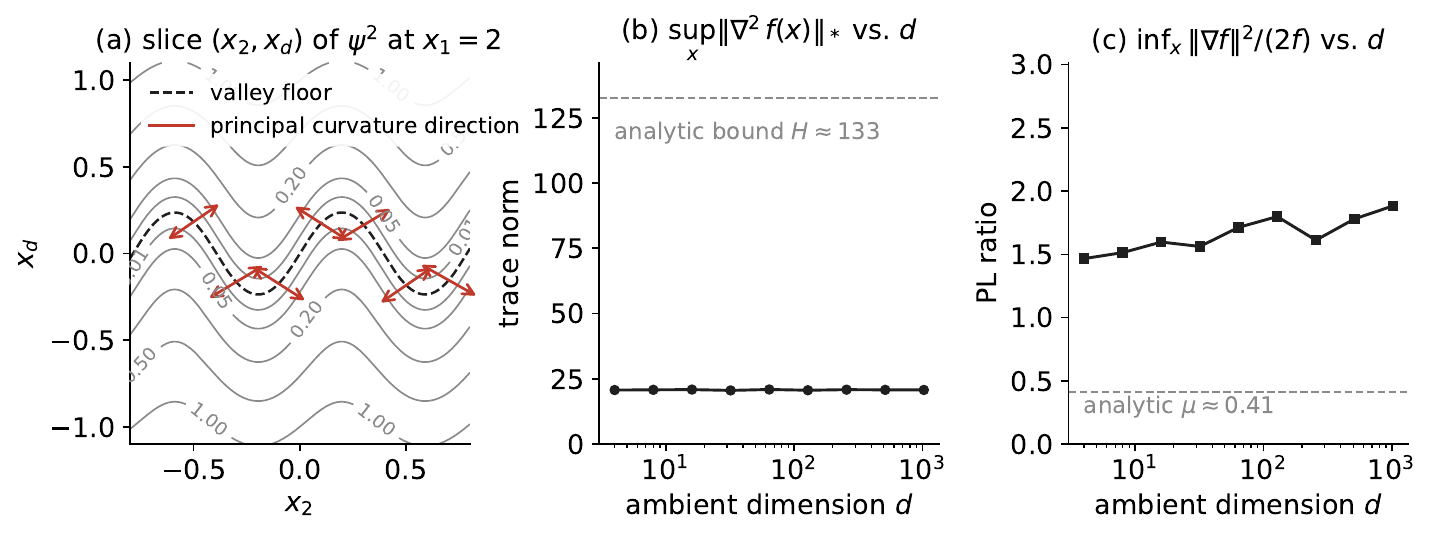}
    \caption{
        \textbf{The Twisted Valley \eqref{eq:twisted_valley} with $(a,\omega,\kappa)=(1/4,8,2)$.}
        (a) Slice $(x_2,x_d)$ of the first term of \eqref{eq:twisted_valley} at $x_1=2$: the valley floor (dashed) and the principal curvature direction (red), which is transverse to the floor and changes along it.
        (b) Largest trace norm of $\nabla^2f$ and (c) smallest PL ratio $\norm*{\nabla f}^2/(2f)$ over $3000$ random points per dimension, together with the analytic constants of \cref{prop:valleypl}; neither depends on $d$.
    }
    \label{fig:intro_geometry}
\end{figure}

This section gives an explicit objective in the class of \cref{ass:pointwise,ass:pl} whose principal curvature direction tilts toward each of $d-2$ coordinate axes in turn as one moves along its valley, while the constants $H$ and $\mu$ do not depend on $d$ (\cref{subsec:twisted_construction}).
It then uses this objective to show that the envelope conditions of prior analyses pay for this rotation, whereas ours does not (\cref{subsec:envelope_comparison}).

\subsection{Construction}\label{subsec:twisted_construction}

The objective consists of a valley whose floor is bent by a sum of localized bumps, one for each coordinate direction.
For $a,\omega,\kappa>0$, define
\begin{align}\label{eq:twisted_valley}
    f(x)\coloneqq\paren*{x_d-\frac{\Lambda(x)}{1+x_d^2}}^2+\frac{\kappa}{2}x_1^2,
    \qquad
    \Lambda(x)\coloneqq a\sum_{k=2}^{d-1}\sin(\omega x_k)\,\bigl(1-(x_1-k)^2\bigr)_+^3,
\end{align}
where $(\cdot)_+\coloneqq\max\{\cdot,0\}$.
The factor $(1-(x_1-k)^2)_+^3$ is $C^2$ in $x_1$ and vanishes unless $\abs{x_1-k}<1$, that is, outside the $k$-th \emph{window}.
Hence, for each value of $x_1$ at most two terms of $\Lambda$ are nonzero, and $f$ depends only on $x_1$, $x_d$, and the one or two coordinates $x_k$ with $\abs{x_1-k}<1$.
The first term vanishes exactly on the \emph{valley floor}, the set of points with $x_d=\Lambda(x)/(1+x_d^2)$.
The second term decreases along the floor toward the minimizers, at which $x_1=0$ and $x_d=0$.
As the \emph{clock coordinate} $x_1$ moves from $d-1$ to $2$ along the floor, the active coordinate moves from $x_{d-1}$ to $x_2$, and the direction transverse to the floor tilts from $e_d$ toward the active coordinate direction (\cref{fig:intro_geometry}).

\begin{prop}\label{prop:valleypl}
    Let $d\ge4$, $\omega,\kappa>0$, and $0<a<\frac{4}{8+3\sqrt3}$, and let $H=H(a,\omega,\kappa)$ be the explicit constant \eqref{eq:twisted_constants} in \cref{app:application_proofs}, which does not depend on $d$.
    The function \eqref{eq:twisted_valley} has the following properties.
    \begin{enumerate}
        \item[(i)] $f\in C^2(\mathbb{R}^d)$, $f^*=0$, the minimizers are the points with $x_1=x_d=0$, and the valley floor is the graph of a continuous function of $(x_1,\dots,x_{d-1})$ with values in $[-2a,2a]$.
        \item[(ii)] \cref{ass:pointwise} holds with $H$ and \cref{ass:pl} with $\mu=\min\bigl\{2\bigl(1-\frac{3\sqrt3}{4}a\bigr)^2-8a^2,\;\frac{\kappa}{4}\bigr\}$.
    \end{enumerate}
    In particular, for $(a,\omega,\kappa)=(\frac14,8,2)$ we have $H<133$, $\mu>0.41$, and $H/\mu<325$ for every $d\ge4$.
\end{prop}

\cref{prop:valleypl} bounds the curvature transverse to the floor by constants independent of $d$, but the direction of this curvature is not fixed.
At the floor points with $x_d=0$, $x_1=k\in\{2,\dots,d-1\}$, and $x_j\in\frac{\pi}{\omega}\mathbb{Z}$ for all $j\ge2$, the Hessian has rank two, with the eigenvector $e_1$ of eigenvalue $\kappa$ and an eigenvector proportional to $e_d\mp a\omega\,e_k$ with eigenvalue $2(1+a^2\omega^2)$, as a direct computation from \eqref{eq:twisted_valley} shows.
For the parameters in \cref{fig:intro_geometry}, $2(1+a^2\omega^2)>\kappa$, making the latter eigenvector the principal curvature direction. It is tilted from $e_d$ by the angle $\arctan(a\omega)$ toward $e_2,e_3,\dots,e_{d-1}$ in turn as $x_1$ increases, and no subspace of dimension smaller than $d-2$ contains all of these directions, whereas $H$ and $\mu$ remain fixed.
Moreover, $\operatorname{rank}\nabla^2f\le4$ everywhere, and $f$ is not convex because $\nabla^2f$ is indefinite at some points.
By \cref{cor:complexity}(ii) with exact function values, $h=\frac{1}{100H}$, and $\nu^2=\frac{\mu\epsilon}{156H^2}$, \cref{alg:zo_gd} reaches $\mathbb{E}\sbra*{f(x_T)}\le\epsilon$ after $T=\mathcal{O}\paren*{\frac{H}{\mu}\log\frac{f(x_0)}{\epsilon}}$ iterations, and neither $T$ nor $\nu$ depends on $d$.

\subsection{Comparison with Envelope Conditions}\label{subsec:envelope_comparison}

Since the guarantee above uses only the pointwise constant $H$, the rotation of the curvature costs nothing in our analysis.
Analyses that go beyond quadratics and still replace $d$ by a spectral quantity instead bound the Hessian on a region by a single matrix, a curvature envelope.
Such a matrix cannot follow the rotation: it has to cover at once every curvature direction met in the region.
We now make this precise.

DPZero \citep{zhang2024dpzero} requires a global two-sided envelope, a matrix $A\succeq0$ with $-A\preceq\nabla^2f(y)\preceq A$ for every $y\in\mathbb{R}^d$.
A two-sided envelope implies $\tnorm{\nabla^2f(y)}\le\Tr(A)$ (\cref{lem:envelope_implies_pointwise}), and the condition of DPZero therefore implies \cref{ass:pointwise} with $H=\Tr(A)$.
MeZO \citep{malladi2023fine} requires a local one-sided envelope, a matrix $A_t$ with $\nabla^2f(y)\preceq A_t$ for every $y$ in a ball around the iterate $x_t$ whose radius is at least $\eta d\norm*{\nabla f(x_t)}$, where $\eta$ is the step size.\footnote{A one-sided envelope places no bound on the negative eigenvalues of the Hessian, and the condition of MeZO does not imply \cref{ass:pointwise} with a constant independent of $d$.}
Both analyses replace $d$ by the effective rank $\Tr(A)/\opnorm{A}$ of the envelope, with $A=A_t$ for MeZO.

On the Twisted Valley, each window carries curvature along its own axis $e_k$, and we can show that a matrix that dominates the Hessian from above must pay for every window its neighborhood meets.
The following proposition quantifies this cost for a ball of radius $r$.

\begin{prop}\label{prop:no_envelope}
    Let $d\ge4$, let $f$ be the function \eqref{eq:twisted_valley} with the constant $H$ of \cref{prop:valleypl}, let $x\in\mathbb{R}^d$ with $2\le x_1\le d-1$, and let $r>0$.
    \begin{enumerate}
        \item[(i)] If $r^2\ge1+x_d^2+\pi^2/(4\omega^2)$ and a symmetric matrix $A$ satisfies $\nabla^2f(y)\preceq A$ for all $y$ with $\norm*{y-x}\le r$, then
        \begin{align}\label{eq:no_envelope}
            \Tr(A)\ge2a^2\omega^2\min\bigl\{\lfloor\rho\rfloor,\,d-2\bigr\},
            \qquad
            \rho\coloneqq\sqrt{r^2-x_d^2-\pi^2/(4\omega^2)}.
        \end{align}
        \item[(ii)] There is $A\succeq0$ with $-A\preceq\nabla^2f(y)\preceq A$ for all $y$ with $\norm*{y-x}\le r$ and $\Tr(A)\le H\min\{2r+5,\,d\}$.
    \end{enumerate}
\end{prop}

The size of the neighborhood therefore decides what the rotation costs.
The global envelope of DPZero meets every window and has trace at least $2a^2\omega^2(d-2)$, which grows linearly in $d$.
In the analysis of MeZO, the radius of the ball is at least $\eta d\norm*{\nabla f(x_t)}$.
On the valley floor $x_d=\Lambda(x)/(1+x_d^2)$, the gradient is $\nabla f(x)=\kappa x_1e_1$, whose norm $\kappa\abs{x_1}$ does not depend on $d$ for a fixed $x_1$.
At a step size $\eta$ independent of $d$, as in \citet{malladi2023fine}, the radius therefore grows linearly in $d$.
By \cref{prop:no_envelope}(i), the trace of the envelope then grows linearly as well.
Keeping the radius bounded instead requires $\eta=\mathcal{O}(1/d)$, which reduces the decrease per iteration by a factor of $d$, as the classical step size $1/(dL)$ does.
The Twisted Valley thus satisfies \cref{ass:pointwise} with a constant independent of $d$, whereas the envelope analyses pay a factor of $d$ on it, in the trace of the envelope or in the step size.

% !TEX root = ../main.tex
\section{Numerical Experiments} \label{sec:experiments}

In this section, we numerically illustrate the prediction of \cref{thm:stationary_convergence,thm:main_convergence} that the query complexity of ZO-Gauss (\cref{alg:zo_gd}) is governed by the trace norm $H$ rather than by the ambient dimension $d$.
We do so on the Twisted Valley \eqref{eq:twisted_valley} for $d$ up to $50000$ (\cref{sec:experiments_twisted}) and on the forward-only adaptation of a CNN and a small Vision Transformer whose trainable dimension is varied by a factor of thirteen (\cref{subsec:vision}).
As a baseline we use ZO-Coord, the zeroth-order counterpart of randomized coordinate descent \citep{nesterov2012efficiency,richtarik2014iteration}, which probes a single uniformly random coordinate axis $e_i$, $i\sim\mathrm{Unif}([d])$, per iteration and uses the estimator
\begin{equation} \label{eq:zo_coord}
    g_{\text{coord}}(x) = d\,\frac{f(x + \nu e_i) - f(x - \nu e_i)}{2\nu} e_i,
\end{equation}
whose factor $d$ makes its expectation over $i$ the central-difference approximation of $\nabla f(x)$.
We compare ZO-Gauss with further zeroth-order baselines in \cref{app:twisted_baselines}.

\subsection{Experiments on the Twisted Valley} \label{sec:experiments_twisted}

\begin{figure*}[tp]
    \centering
    \begin{minipage}[t]{0.45\textwidth}
        \centering
        \includegraphics[width=\linewidth]{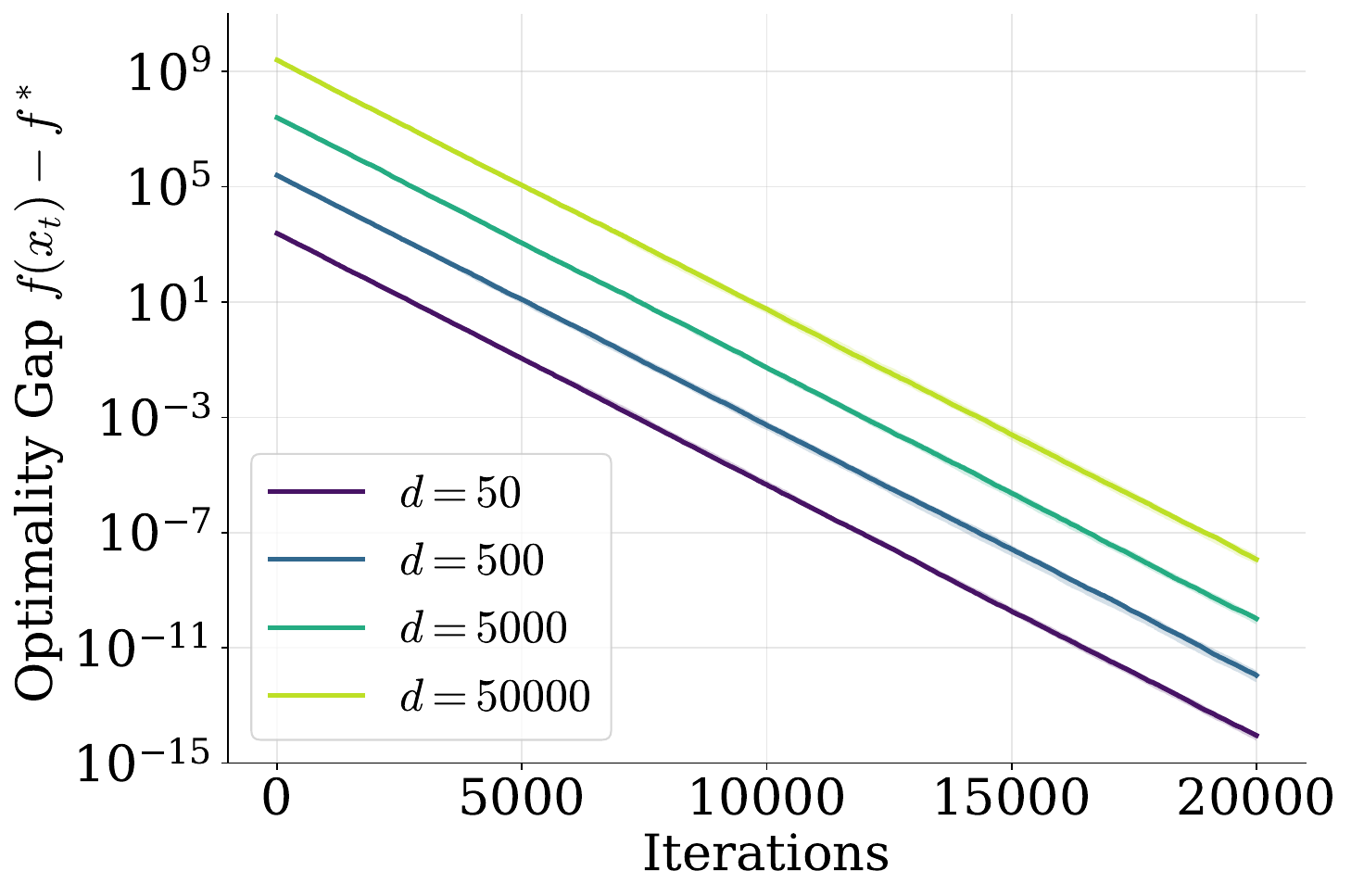}
        \vspace{-3mm}
        \caption{\textbf{ZO-Gauss on the Twisted Valley \eqref{eq:twisted_valley}} from $x_1=d-1$, crossing all windows, for $d\in\{50,500,5000,50000\}$ ($h=5\times10^{-4}$; lines are pointwise medians over $20$ runs, bands the $10$th to $90$th percentiles).}
        \label{fig:twisted_gauss}
    \end{minipage}
    \hfill
    \begin{minipage}[t]{0.45\textwidth}
        \centering
        \includegraphics[width=\linewidth]{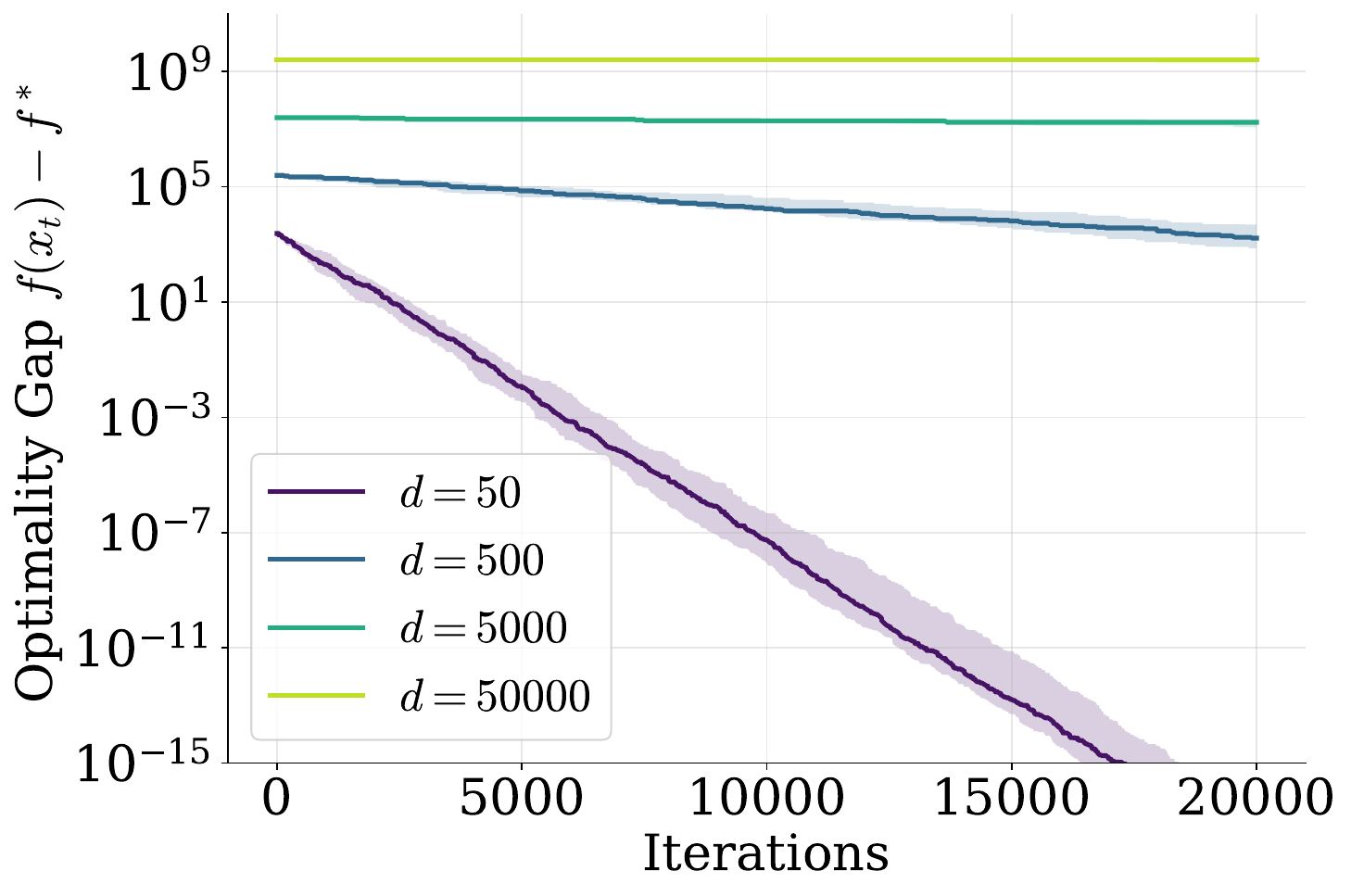}
        \vspace{-3mm}
        \caption{\textbf{ZO-Coord on the Twisted Valley} from $x_1=d-1$ with the step size $h=0.03/d$ (medians and percentile bands as in \cref{fig:twisted_gauss}, same axes).}
        \label{fig:twisted_coord}
    \end{minipage}
\end{figure*}

We minimize the Twisted Valley \eqref{eq:twisted_valley} with $(a,\omega,\kappa)=(\frac14,8,2)$, the parameters certified in \cref{prop:valleypl}, $\nu=10^{-2}$, and $20$ runs per dimension.
All runs start from $x_1=d-1$, $x_k=0.1$ for $2\le k\le d-1$, and $x_d=1$.
From this initial point, the quadratic term pulls the clock coordinate $x_1$ through all $d-2$ windows $k=d-1,\dots,2$.
ZO-Gauss uses $h_t=5\times10^{-4}$.
This is larger than $\frac{1}{100H}\approx7.5\times10^{-5}$, the largest step size allowed by \cref{thm:main_convergence}, whose constants are not optimized.
With $h=0.03/d$, the ZO-Coord update along the sampled axis is $0.03$ times the finite difference.
\cref{fig:twisted_gauss,fig:twisted_coord} report the optimality gap $f(x_t)-f^*$.

For ZO-Gauss the curves are parallel: the optimality gap decreases at a rate that does not depend on $d$.
They are shifted upward only because the initial gap $f(x_0)\approx\frac{\kappa}{2}(d-1)^2$ grows with $d$, which enters through the factor $\log(f(x_0)/\epsilon)$ in \cref{cor:complexity}(ii).
The lower bound on the global envelope trace grows roughly a thousandfold from $d=50$ to $d=50000$ (\cref{subsec:envelope_comparison}).
At every tested dimension, ZO-Gauss takes about $2300$ iterations to reduce the median gap by a factor of $100$, and removing the rotation by setting $\Lambda\equiv0$ changes this count by at most two iterations.
ZO-Coord moves $x_1$ only when the first axis is sampled, which happens with probability $1/d$.
Progress slows as $d$ grows. For $d\ge5000$, the optimality gap stays close to its initial value.

\subsection{Forward-Only Adaptation of a CNN and a Vision Transformer} \label{subsec:vision}

\begin{figure}[t]
    \centering
    \includegraphics[width=\linewidth]{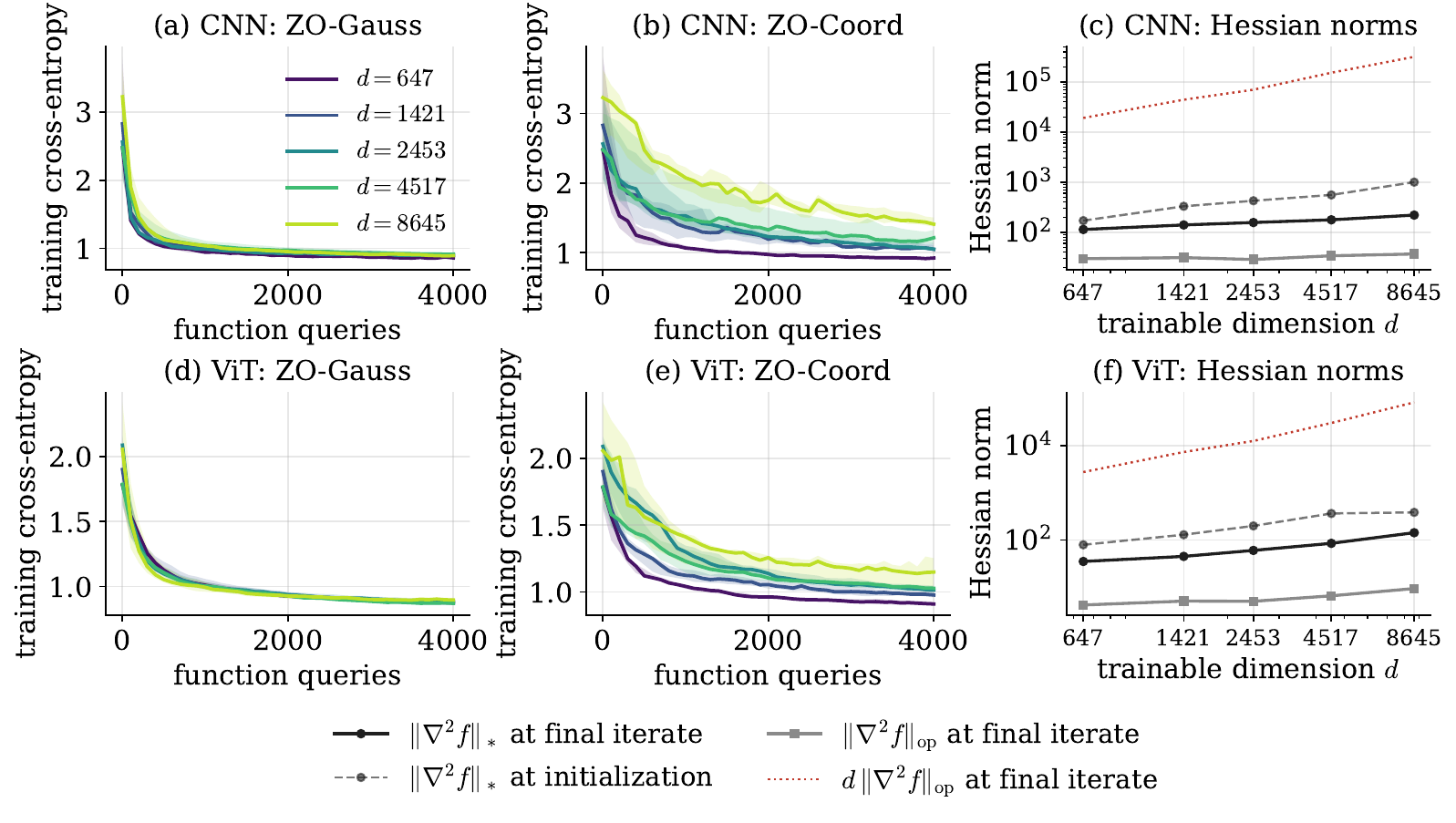}
    \caption{\textbf{Forward-only adaptation on CIFAR-10 for trainable dimensions $d$ between $647$ and $8645$}: (a, b, d, e) training cross-entropy of ZO-Gauss and ZO-Coord over $4000$ function queries (medians over five seeds with $10$th to $90$th percentile bands); (c, f) trace norm of the Hessian at initialization and at the final ZO-Gauss iterate, its operator norm, and the reference $d\,\opnorm{\nabla^2f}$.}
    \label{fig:vision_dimension}
\end{figure}

We split CIFAR-10 into a source task (classes $0$--$4$) and a target task (classes $5$--$9$), pre-train a three-layer CNN and a small Vision Transformer (ViT) on the source task with first-order optimization, and freeze them.
On the target task, we train a residual adapter of width $r\in\{2,8,16,32,64\}$ ($64\to r\to64$ with $\tanh$ activation, initialized as the identity) together with a new five-way head with function values only.
The trainable dimension $d=129r+389$ ranges from $647$ to $8645$.
A query is the cross-entropy on a minibatch of $128$ target images with $\nu=10^{-3}$.
Each configuration is run for $4000$ queries and five seeds with a step size chosen by a pilot run, and the exact Hessian of the training loss is computed by automatic differentiation at the initial and final ZO-Gauss iterates (see \cref{app:vision_setup} for details).

As $d$ grows from $647$ to $8645$ in \cref{fig:vision_dimension}, ZO-Gauss keeps a final training loss of about $0.9$ and a target test accuracy of about $65\%$ on both models, whereas the loss of ZO-Coord grows by about a half on the CNN and a quarter on the ViT (\cref{tab:vision_dimension}).
The trace norm grows with $d$ but stays far below $d\,\opnorm{\nabla^2f}$ (panels (c) and (f)).
At $d=2453$, the Hessian has no spectral gap, and its leading eigenspaces change along the trajectory while the trace norm stays bounded (\cref{subsec:vit_spectrum}).
Within the budget, however, ZO-Gauss without the adapter ($r=0$, $d=389$) reaches the same loss, whereas Adam lowers the training loss monotonically in $r$ (\cref{app:vision_reference}).
The added dimensions thus do not slow ZO-Gauss but slow ZO-Coord, which samples each coordinate only with probability $1/d$, as in \cref{sec:experiments_twisted}.
In \cref{app:vision_lpft}, we start the head at the optimum of the head-only model and verify that the added dimensions then help ZO-Gauss lower the loss below this optimum, by about as much as gradient descent with the same step size.

% !TEX root = ../main.tex
\section{Conclusion} \label{sec:conclusion}

We analyzed the standard two-point Gaussian estimator with exact or noisy function values under a pointwise bound $H$ on the trace norm of the Hessian.
The stationarity and PL rates require no curvature envelope, and the dimension enters them and the finite-difference radius only through $H$.
Numerically, ZO-Gauss crosses every window of the Twisted Valley at a rate independent of $d$ and, within a fixed budget, is insensitive to the trainable dimension of a CNN and a Vision Transformer adapter, whereas coordinate probing degrades with $d$.
Sharper constants, which would enlarge the admissible step size, and a probe-distribution theory covering the random subspace and sparse estimators are left for future work.

\bibliography{main}
\bibliographystyle{environment/iclr2027_conference}

\newpage
\appendix
\crefalias{section}{appendix}
\crefalias{subsection}{appendix}
% !TEX root = ../main.tex
\section{Proofs of \texorpdfstring{\cref{thm:stationary_convergence,thm:main_convergence}}{the Main Results}}
\label{sec:mainproof}

In this section, we prove \cref{thm:stationary_convergence,thm:main_convergence} and \cref{cor:complexity} from the one-step descent inequality in \cref{prop:pointwise_descent}.

At a fixed iterate $x_t$, define the first-order Taylor remainder by
\begin{align}
    \Phi(z)\coloneqq f(x_t+z)-f(x_t)-\nabla f(x_t)^\top z . \label{eq:Phi_def}
\end{align}
As discussed in the proof outline, we use Gaussian smoothing to bound the second term on the right-hand side of \eqref{eq:outline_descent} (see \eqref{eq:smoothed_cross}).
For the last term, we use symmetrization and the Hessian trace-norm bound to control the derivative of $s\mapsto\Phi(su_t)$ in mean square at each fixed $s$ (\cref{lem:poincare,lem:ray}).
Integrating from $0$ to $-h\tilde D_t$ then bounds the expected absolute remainder without a factor of $d$, even though $\tilde D_t$ depends on $u_t$ (\cref{lem:random_radius,lem:fd_moments}).

\begin{lemm}\label{lem:Phi_props}
Suppose \cref{ass:pointwise} holds. Then $\Phi(\mathbf{0})=0$, $\nabla\Phi(\mathbf{0})=\mathbf{0}$, and
\begin{align}\label{eq:Phi_hyp}
    \tnorm{\nabla^2\Phi(z)}\le H\qquad\text{for all }z\in\mathbb{R}^d.
\end{align}
Consequently, it holds that
\begin{align}\label{eq:crude}
    \abs{\Phi(z)}\le\frac{H}{2}\norm*{z}^2,\qquad \norm*{\nabla\Phi(z)}\le H\norm*{z}.
\end{align}
\end{lemm}
\begin{proof}
The first two identities follow from \eqref{eq:Phi_def}, and $\nabla^2\Phi(z)=\nabla^2 f(x_t+z)$ has trace norm at most $H$ by \cref{ass:pointwise}.
Since $\opnorm{\nabla^2\Phi}\le\tnorm{\nabla^2\Phi}$, Taylor's theorem around $z=\mathbf{0}$ gives \eqref{eq:crude}.
\end{proof}

We write $\mathcal{T}(H)$ for the class of functions $\phi\in C^2(\mathbb{R}^d)$ with $\phi(\mathbf{0})=0$, $\nabla\phi(\mathbf{0})=\mathbf{0}$, and $\tnorm{\nabla^2\phi(z)}\le H$ for all $z\in\mathbb{R}^d$.
\cref{lem:Phi_props} states that $\Phi\in\mathcal{T}(H)$, and \eqref{eq:crude} holds for every $\phi\in\mathcal{T}(H)$ with the same proof.

Let $u\sim\mathcal{N}(0,I_d)$, which represents a random direction in \eqref{eq:estimator}.
Let $O(d)$ denote the group of $d\times d$ orthogonal matrices.
For a unit vector $v\in\mathbb{R}^d$, write $P_\perp\coloneqq I_d-vv^\top$, let $G_v\coloneqq\{Q\in O(d):Qv=v\}\cong O(d-1)$ with Haar probability measure $dQ$, and define the symmetrization of $\Phi$ about the axis $v$ by $\bar\Phi_v(z)\coloneqq\int_{G_v}\Phi(Qz) dQ$.
Since $Qu\overset{d}{=}u$ for every $Q\in G_v$,
\begin{align}
    \mathbb{E}\sbra*{\Phi(u)}=\int_{G_v}\mathbb{E}\sbra*{\Phi(Qu)} dQ=\mathbb{E}\sbra*{\bar\Phi_v(u)}.
\end{align}
The average $\bar\Phi_v$ is invariant under $G_v$.
As a result, at every point off the line spanned by $v$, its Hessian has an eigenvalue of multiplicity at least $d-2$, which the trace-norm bound forces to be at most $H/(d-2)$ in absolute value (\cref{lem:sym}).

\begin{lemm}\label{lem:sym}
    Let $d\ge3$. 
    If \cref{ass:pointwise} holds, then for all $z\in\mathbb{R}^d$,
    \begin{align}\label{eq:sym_bound}
        \abs{\bar\Phi_v(z)}
        \le\frac{H}{2} (v^\top z)^2+\frac{H}{2(d-2)} \norm*{P_\perp z}^2 .
    \end{align}
\end{lemm}
\begin{proof}
\emph{Step 1: Properties of $\bar\Phi_v$.}
Since $G_v$ is compact and $\Phi\in C^2$, differentiation under the integral gives 
\begin{align}
    \nabla\bar\Phi_v(z)=\int Q^\top\nabla\Phi(Qz) dQ
\end{align}
and 
\begin{align}
    \nabla^2\bar\Phi_v(z)=\int Q^\top\nabla^2\Phi(Qz)Q dQ.
\end{align}
Hence $\bar\Phi_v(\mathbf{0})=0$, $\nabla\bar\Phi_v(\mathbf{0})=\mathbf{0}$, and, by Jensen's inequality, the orthogonal invariance of the trace norm, and $\Phi\in\mathcal{T}(H)$ (\cref{lem:Phi_props}), we obtain
\begin{align}
    \tnorm{\nabla^2\bar\Phi_v(z)}\le\int\tnorm{\nabla^2\Phi(Qz)} dQ\le H.
\end{align}
By right-invariance of the Haar measure, $\bar\Phi_v(Q_0z)=\bar\Phi_v(z)$ for every $Q_0\in G_v$.
If $z,z'\in\mathbb{R}^d$ satisfy $v^\top z=v^\top z'$ and $\norm*{P_\perp z}=\norm*{P_\perp z'}$, then some orthogonal matrix $Q$ fixes $v$ and maps $P_\perp z$ to $P_\perp z'$.
This $Q$ belongs to $G_v$ and satisfies $Qz=z'$, and hence $\bar\Phi_v(z)=\bar\Phi_v(z')$.
Thus $\bar\Phi_v(z)$ depends on $z$ only through $v^\top z$ and $\norm*{P_\perp z}$: there is a function $\varphi:\mathbb{R}\times[0,\infty)\to\mathbb{R}$ with
\begin{align}
    \bar\Phi_v(z)=\varphi(s,\rho),\qquad s\coloneqq v^\top z,\quad \rho\coloneqq\norm*{P_\perp z}.
\end{align}
Concretely, $\varphi(s,\rho)=\bar\Phi_v(sv+\rho w)$ for any fixed unit vector $w\perp v$, which shows that $\varphi$ is twice continuously differentiable.

\emph{Step 2: The multiplicity-$(d-2)$ eigenvalue.}
Fix $z$ with $\rho>0$ and choose an orthonormal basis $b_1,\dots,b_d$ of $\mathbb{R}^d$ with $b_1=v$ and $b_2=P_\perp z/\rho$.
Since $v^\top(z+tb_i)=s$ and $\norm*{P_\perp(z+tb_i)}=\sqrt{\rho^2+t^2}$ for $i\ge3$ and $t\in\mathbb{R}$, we have
\begin{align}
    \bar\Phi_v(z+tb_i)=\varphi\paren*{s,\sqrt{\rho^2+t^2}},
    \qquad
    b_i^\top\nabla^2\bar\Phi_v(z) b_i=\frac{d^2}{dt^2}\bar\Phi_v(z+tb_i)\Big|_{t=0}=\frac{\varphi_\rho(s,\rho)}{\rho}.
\end{align}
Similarly, for $i\ge3$ and $j\ne i$,
\begin{align}
    \bar\Phi_v(z+tb_i+t'b_j)=
    \begin{cases}
        \varphi\paren*{s+t',\sqrt{\rho^2+t^2}}, & j=1,\\
        \varphi\paren*{s,\sqrt{(\rho+t')^2+t^2}}, & j=2,\\
        \varphi\paren*{s,\sqrt{\rho^2+t^2+t'^2}}, & j\ge3,
    \end{cases}
\end{align}
and since each right-hand side depends on $t$ only through $t^2$, its mixed derivative $\partial_t\partial_{t'}$ vanishes at $(t,t')=(0,0)$, i.e., $b_j^\top\nabla^2\bar\Phi_v(z) b_i=0$.
Hence $\nabla^2\bar\Phi_v(z) b_i=\frac{\varphi_\rho(s,\rho)}{\rho} b_i$ for $i=3,\dots,d$, that is, $\frac{\varphi_\rho(s,\rho)}{\rho}$ is an eigenvalue of $\nabla^2\bar\Phi_v(z)$ of multiplicity at least $d-2$.
Since the trace norm is the sum of the absolute values of the eigenvalues,
\begin{align}
    (d-2) \frac{\abs{\varphi_\rho(s,\rho)}}{\rho}\le\tnorm{\nabla^2\bar\Phi_v(z)}\le H,
\end{align}
which gives
\begin{align}
    \abs{\varphi_\rho(s,\rho)}\le\frac{H\rho}{d-2}.
\end{align}
Also $\varphi_{ss}(s,\rho)=v^\top\nabla^2\bar\Phi_v(z)v$, which gives $\abs{\varphi_{ss}}\le\opnorm{\nabla^2\bar\Phi_v}\le H$.
This bound holds for $\rho=0$ as well, since $\varphi(s,0)=\bar\Phi_v(sv)$.

\emph{Step 3: Integration.}
Since $\bar\Phi_v(z)=\varphi(s,\rho)$ with $s=v^\top z$ and $\rho=\norm*{P_\perp z}$, the triangle inequality gives
\begin{align}
    \abs{\bar\Phi_v(z)}=\abs{\varphi(s,\rho)}\le\abs{\varphi(s,0)}+\abs{\varphi(s,\rho)-\varphi(s,0)}.
\end{align}
By Step 1, $\varphi(0,0)=\bar\Phi_v(\mathbf{0})=0$ and $\varphi_s(0,0)=v^\top\nabla\bar\Phi_v(\mathbf{0})=0$.
Hence Taylor's theorem with integral remainder in $s$, together with $\abs{\varphi_{ss}}\le H$ from Step 2, gives
\begin{align}
    \abs{\varphi(s,0)}=\abs{\int_0^s(s-r) \varphi_{ss}(r,0) dr}\le H\abs{\int_0^s(s-r) dr}=\frac{Hs^2}{2}.
\end{align}
Next, the fundamental theorem of calculus in $\rho$, together with $\abs{\varphi_\rho(s,r)}\le\frac{Hr}{d-2}$ for $r>0$ from Step 2, gives
\begin{align}
    \abs{\varphi(s,\rho)-\varphi(s,0)}=\abs{\int_0^\rho\varphi_\rho(s,r) dr}\le\int_0^\rho\frac{Hr}{d-2} dr=\frac{H\rho^2}{2(d-2)},
\end{align}
which proves \eqref{eq:sym_bound}.
\end{proof}

We use the following consequence of \cref{lem:sym} in the proof of \cref{lem:poincare}.

\begin{lemm}\label{lem:sym_expectation}
    Let $d\ge3$ and suppose \cref{ass:pointwise} holds.
    If $\theta,\eta:\mathbb{R}^d\to\mathbb{R}$ are measurable and $G_v$-invariant, i.e., $\theta(Qu)=\theta(u)$ and $\eta(Qu)=\eta(u)$ for $Q\in G_v$, and $\mathbb{E}_u\sbra*{\theta(u)^2\norm*{u}^2\abs{\eta(u)}}<\infty$, then
    \begin{align}\label{eq:sym_expectation}
        \abs{\mathbb{E}_u\sbra*{\Phi(\theta(u)u) \eta(u)}}
        \le\frac{H}{2} \mathbb{E}_u\sbra*{\theta(u)^2\paren*{(v^\top u)^2+\frac{\norm*{P_\perp u}^2}{d-2}}\abs{\eta(u)}}.
    \end{align}
\end{lemm}
\begin{proof}
For $Q\in G_v$ we have $Q(\theta(u)u)=\theta(Qu) Qu$ and $\eta(u)=\eta(Qu)$, and $Qu\overset{d}{=}u$.
Hence 
$$\mathbb{E}\sbra*{\Phi(\theta(u)u)\eta(u)}=\mathbb{E}\sbra*{\Phi(Q\theta(u)u)\eta(u)}$$ 
for every $Q\in G_v$; integrating over $Q$ and using Fubini's theorem, justified by \eqref{eq:crude} and the moment assumption, gives $$\mathbb{E}\sbra*{\Phi(\theta(u)u)\eta(u)}=\mathbb{E}\sbra*{\bar\Phi_v(\theta(u)u)\eta(u)}.$$
Applying \eqref{eq:sym_bound} with $z=\theta(u)u$ gives the desired result.
\end{proof}

The next lemma bounds the second moment of $\nabla\Phi(u)$ by a constant depending only on $H$, whereas the crude bound \eqref{eq:crude} gives only $H^2\mathbb{E}\sbra*{\norm*{u}^2}=dH^2$.

\begin{lemm}\label{lem:poincare}
Suppose \cref{ass:pointwise} holds. Then
\begin{align}\label{eq:gradPhi2_bound}
    \mathbb{E}\sbra*{\norm*{\nabla\Phi(u)}^2}\le\frac{89}{25}H^2 .
\end{align}
\end{lemm}
\begin{proof}
If $d\le2$, \eqref{eq:crude} gives $\mathbb{E}\sbra*{\norm*{\nabla\Phi(u)}^2}\le dH^2\le\frac{89}{25}H^2$.
We therefore assume $d\ge3$.
We use the Gaussian Poincar\'e inequality $\mathrm{Var}(\phi(u))\le\mathbb{E}\sbra*{\norm*{\nabla\phi(u)}^2}$, valid for every locally Lipschitz $\phi:\mathbb{R}^d\to\mathbb{R}$ with $\mathbb{E}\sbra*{\norm*{\nabla\phi(u)}^2}<\infty$.
Let $m\coloneqq\mathbb{E}\sbra*{\nabla\Phi(u)}$.
The Poincar\'e inequality for $\phi=\partial_i\Phi$, whose gradient is the $i$-th row of $\nabla^2\Phi$, summed over $i$ gives
\begin{align}\label{eq:gradPhi2_decomp}
    \mathbb{E}\sbra*{\norm*{\nabla\Phi(u)}^2}
    =\sum_i\mathrm{Var}(\partial_i\Phi(u))+\norm*{m}^2
    \le\mathbb{E}\sbra*{\fronorm*{\nabla^2\Phi(u)}^2}+\norm*{m}^2
    \le H^2+\norm*{m}^2 .
\end{align}
To bound $\norm*{m}$, assume $m\neq\mathbf{0}$ and put $v\coloneqq m/\norm*{m}$.
Gaussian integration by parts gives $\norm*{m}=\mathbb{E}\sbra*{v^\top\nabla\Phi(u)}=\mathbb{E}\sbra*{(v^\top u)\Phi(u)}$.
Apply \eqref{eq:sym_expectation} with this $v$, $\theta\equiv1$, and $\eta(u)=v^\top u$; since $v^\top u\sim\mathcal{N}(0,1)$ and $\norm*{P_\perp u}^2\sim\chi^2_{d-1}$ are independent,
\begin{align}
    \norm*{m}=\mathbb{E}\sbra*{(v^\top u)\Phi(u)}\le\frac H2 \mathbb{E}\sbra*{\abs{v^\top u}\paren*{(v^\top u)^2+\frac{\norm*{P_\perp u}^2}{d-2}}}
    =\frac H2\sqrt{\frac2\pi}\paren*{2+\frac{d-1}{d-2}}\le\frac85H,
\end{align}
where we use $\mathbb{E}\sbra*{\abs{v^\top u}^3}=2\sqrt{2/\pi}$, $\mathbb{E}\sbra*{\abs{v^\top u}}=\sqrt{2/\pi}\le\frac45$, and $\frac{d-1}{d-2}\le2$.
Inserting this bound into \eqref{eq:gradPhi2_decomp} gives $\mathbb{E}\sbra*{\norm*{\nabla\Phi(u)}^2}\le H^2+\frac{64}{25}H^2=\frac{89}{25}H^2$.
\end{proof}

The proofs of \cref{lem:sym,lem:sym_expectation,lem:poincare} use only the properties of $\Phi$ stated in \cref{lem:Phi_props}.
The three lemmas therefore hold for every $\phi\in\mathcal{T}(H)$ in place of $\Phi$.
We apply them in this form to rescalings and finite differences of $\Phi$.

The next lemma is the key estimate.
At a point $\tau u$ on the ray through $u$, the crude bound \eqref{eq:crude} gives $\abs{u^\top\nabla\phi(\tau u)}\le H\abs{\tau}\norm*{u}^2$, whose second moment is of order $H^2\tau^2d^2$; in root mean square, the derivative along the ray is smaller by a factor of $d$.

\begin{lemm}\label{lem:ray}
    Let $\phi\in\mathcal{T}(H)$ and $\tau\in\mathbb{R}$. Then
    \begin{align}\label{eq:ray}
        \mathbb{E}\sbra*{\paren*{u^\top\nabla\phi(\tau u)}^2}\le10H^2\tau^2 .
    \end{align}
\end{lemm}
\begin{proof}
Since the case $\tau=0$ is trivial, we assume $\tau\neq0$.

Suppose first that $\phi\in C^3$ with bounded third derivatives, and let $\chi(z)\coloneqq\phi(\tau z)$ and $\mathcal{L}\chi(z)\coloneqq\Tr\nabla^2\chi(z)-z^\top\nabla\chi(z)$.
Since $\chi$ and its derivatives up to order three grow at most polynomially, Gaussian integration by parts gives $\mathbb{E}\sbra*{\paren*{\mathcal{L}\chi(u)}^2}=-\mathbb{E}\sbra*{\nabla(\mathcal{L}\chi)(u)^\top\nabla\chi(u)}$ and $\mathbb{E}\sbra*{\partial_i\chi(u)\mathcal{L}(\partial_i\chi)(u)}=-\mathbb{E}\sbra*{\norm*{\nabla\partial_i\chi(u)}^2}$.
Combining them with $\partial_i(\mathcal{L}\chi)=\mathcal{L}(\partial_i\chi)-\partial_i\chi$, we obtain the integrated Bochner identity \citep{bakry2014analysis}
\begin{align}
    \mathbb{E}\sbra*{\paren*{\mathcal{L}\chi(u)}^2}
    &=-\sum_{i=1}^d\mathbb{E}\sbra*{\partial_i\chi(u) \mathcal{L}(\partial_i\chi)(u)}+\mathbb{E}\sbra*{\norm*{\nabla\chi(u)}^2}=\mathbb{E}\sbra*{\fronorm*{\nabla^2\chi(u)}^2}+\mathbb{E}\sbra*{\norm*{\nabla\chi(u)}^2}.
\end{align}
Since $\nabla^2\chi(z)=\tau^2\nabla^2\phi(\tau z)$, we have $\fronorm*{\nabla^2\chi}\le\tnorm{\nabla^2\chi}\le\tau^2H$ and $\abs{\Tr\nabla^2\chi}\le\tau^2H$.
Moreover, since $\chi/\tau^2\in\mathcal{T}(H)$, \cref{lem:poincare} gives $\mathbb{E}\sbra*{\norm*{\nabla\chi(u)}^2}\le\frac{89}{25}\tau^4H^2$, and hence $\mathbb{E}\sbra*{(\mathcal{L}\chi(u))^2}\le\frac{114}{25}\tau^4H^2$.
Since $\tau u^\top\nabla\phi(\tau u)=u^\top\nabla\chi(u)=\Tr\nabla^2\chi(u)-\mathcal{L}\chi(u)$, Minkowski's inequality and these two bounds give
\begin{align}
    \tau^2\mathbb{E}\sbra*{\paren*{u^\top\nabla\phi(\tau u)}^2}
    &=\mathbb{E}\sbra*{\paren*{\Tr\nabla^2\chi(u)-\mathcal{L}\chi(u)}^2}\nonumber\\
    &\le\paren*{\sqrt{\mathbb{E}\sbra*{\paren*{\Tr\nabla^2\chi(u)}^2}}+\sqrt{\mathbb{E}\sbra*{\paren*{\mathcal{L}\chi(u)}^2}}}^2\\
    &\le\paren*{1+\sqrt{\frac{114}{25}}}^2\tau^4H^2\le10\tau^4H^2.
\end{align}
Dividing by $\tau^2$ yields \eqref{eq:ray}.

For general $\phi\in\mathcal{T}(H)$, let $\rho_\varepsilon$ be a smooth probability density supported in the ball of radius $\varepsilon$, let $\phi_\varepsilon\coloneqq\phi*\rho_\varepsilon$, and let $\hat\phi_\varepsilon(z)\coloneqq\phi_\varepsilon(z)-\phi_\varepsilon(\mathbf{0})-\nabla\phi_\varepsilon(\mathbf{0})^\top z$.
Then $\nabla^2\hat\phi_\varepsilon=(\nabla^2\phi)*\rho_\varepsilon$ has trace norm at most $H$ by the convexity of the trace norm, and the third derivatives $(\nabla^2\phi)*\nabla\rho_\varepsilon$ are bounded since $\opnorm{\nabla^2\phi}\le H$; hence $\hat\phi_\varepsilon\in\mathcal{T}(H)$ satisfies \eqref{eq:ray}.
As $\varepsilon\to0$, $\nabla\phi_\varepsilon\to\nabla\phi$ pointwise and $\nabla\phi_\varepsilon(\mathbf{0})\to\nabla\phi(\mathbf{0})=\mathbf{0}$, which implies $u^\top\nabla\hat\phi_\varepsilon(\tau u)\to u^\top\nabla\phi(\tau u)$.
Since $\abs{u^\top\nabla\hat\phi_\varepsilon(\tau u)}\le H\abs{\tau}\norm*{u}^2$ by \eqref{eq:crude}, dominated convergence yields \eqref{eq:ray} for $\phi$.
\end{proof}

In the one-step analysis, $\Phi$ is evaluated at the update $-h\tilde D_tu_t$, which lies on the ray through $u_t$ at a radius that is random and depends on $u_t$.
By integrating \eqref{eq:ray} along the ray, the next lemma bounds $\phi$ at such a point in terms of the sixth moment of the radius alone, whatever its dependence on $u$.

\begin{lemm}\label{lem:random_radius}
    Let $\phi\in\mathcal{T}(H)$, and let $\theta$ be a real random variable, defined on the same probability space as $u$ and possibly dependent on it, with $\mathbb{E}\sbra*{\theta^6}<\infty$. Then
    \begin{align}\label{eq:random_radius}
        \mathbb{E}\sbra*{\abs{\phi(\theta u)}}\le7H\paren*{\mathbb{E}\sbra*{\theta^6}}^{1/3} .
    \end{align}
\end{lemm}
\begin{proof}
For fixed $u$, let $G(s)\coloneqq u^\top\nabla\phi(s u)=\frac{d}{ds}\phi(s u)$.
Since $\phi(\mathbf{0})=0$,
\begin{align}
    \abs{\phi(\theta u)}=\abs{\int_0^\theta G(s) ds}
    \le\int_0^\infty\paren*{\mathbf{1}_{\{\theta\ge s\}}\abs{G(s)}+\mathbf{1}_{\{\theta\le-s\}}\abs{G(-s)}}ds .
\end{align}
Taking expectations, we obtain
\begin{align}
    \mathbb{E}\sbra*{\abs{\phi(\theta u)}}
    &\le\int_0^\infty\paren*{\mathbb{E}\sbra*{\mathbf{1}_{\{\theta\ge s\}}\abs{G(s)}}+\mathbb{E}\sbra*{\mathbf{1}_{\{\theta\le-s\}}\abs{G(-s)}}}ds\\
    &\le\int_0^\infty\paren*{\sqrt{P(\theta\ge s)}\sqrt{\mathbb{E}\sbra*{G(s)^2}}+\sqrt{P(\theta\le-s)}\sqrt{\mathbb{E}\sbra*{G(-s)^2}}}ds\\
    &\le\sqrt{10}H\int_0^\infty s\paren*{\sqrt{P(\theta\ge s)}+\sqrt{P(\theta\le-s)}}ds\\
    &\le\sqrt{20}H\int_0^\infty s\sqrt{P(\abs{\theta}\ge s)}ds .
\end{align}
The first inequality uses Tonelli's theorem, and the second uses the Cauchy--Schwarz inequality for each $s$.
The third follows from \eqref{eq:ray} with $\tau=\pm s$, which gives $\mathbb{E}\sbra*{G(\pm s)^2}\le10H^2s^2$.
The last uses $\sqrt p+\sqrt q\le\sqrt{2(p+q)}$ together with $P(\theta\ge s)+P(\theta\le-s)=P(\abs{\theta}\ge s)$ for $s>0$.
By Markov's inequality, $P(\abs{\theta}\ge s)\le\min\{1,M/s^6\}$ with $M\coloneqq\mathbb{E}\sbra*{\theta^6}$.
Setting $s_0\coloneqq M^{1/6}$, we obtain
\begin{align}
    \int_0^\infty s\sqrt{P(\abs{\theta}\ge s)} ds
    \le\int_0^{s_0} s ds+\int_{s_0}^\infty\frac{\sqrt M}{s^2}ds
    =\frac{s_0^2}{2}+\frac{\sqrt M}{s_0}
    =\frac32M^{1/3} ,
\end{align}
and \eqref{eq:random_radius} follows from $\frac32\sqrt{20}<7$.
\end{proof}

For the finite difference $\frac12\paren*{\phi(\nu u)-\phi(-\nu u)}$, the crude bound \eqref{eq:crude} gives only $\frac{H\nu^2}{2}\norm*{u}^2$, whose sixth moment grows like $d^6$.
The last lemma removes this dependence on $d$ by applying the Gaussian Poincar\'e inequality to powers of the finite difference and of its gradient norm.

\begin{lemm}\label{lem:fd_moments}
    Let $\phi\in\mathcal{T}(H)$, $\nu>0$, and $\Psi(z)\coloneqq\frac12\paren*{\phi(\nu z)-\phi(-\nu z)}$. Then $\paren*{\mathbb{E}\sbra*{\Psi(u)^6}}^{1/6}\le\frac{23}{2}\nu^2H$.
\end{lemm}
\begin{proof}
The function $\Psi$ lies in $\mathcal{T}(\nu^2H)$: $\Psi(\mathbf{0})=0$, $\nabla\Psi(z)=\frac\nu2\paren*{\nabla\phi(\nu z)+\nabla\phi(-\nu z)}$ vanishes at $\mathbf{0}$, and $\nabla^2\Psi(z)=\frac{\nu^2}{2}\paren*{\nabla^2\phi(\nu z)-\nabla^2\phi(-\nu z)}$ has trace norm at most $\nu^2H$.

Write $L\coloneqq\nu^2H$ and $G\coloneqq\norm*{\nabla\Psi}$.
Since $\opnorm{\nabla^2\Psi}\le L$, $G$ is $L$-Lipschitz, and \cref{lem:poincare} for $\Psi$ gives $\mathbb{E}\sbra*{G(u)^2}\le\frac{89}{25}L^2$.
By applying the Poincar\'e inequality to the powers $\tilde G^k$ of $\tilde G\coloneqq G-\mathbb{E}\sbra*{G(u)}$, which are locally Lipschitz with $\norm*{\nabla\tilde G^k}\le k\abs{\tilde G}^{k-1}L$ almost everywhere, we obtain $\mathbb{E}\sbra*{\tilde G^2}\le L^2$ for $k=1$ and $\mathrm{Var}(\tilde G^2)\le4L^2\mathbb{E}\sbra*{\tilde G^2}\le4L^4$ for $k=2$.
These two bounds together imply $\mathbb{E}\sbra*{\tilde G^4}\le5L^4$.
For $k=3$, the Poincar\'e inequality and the Cauchy--Schwarz inequality then give
\begin{align}
    \mathrm{Var}(\tilde G^3)\le9L^2\mathbb{E}\sbra*{\tilde G^4}\le45L^6 \quad\text{and}\quad \paren*{\mathbb{E}\sbra*{\tilde G^3}}^2\le\mathbb{E}\sbra*{\tilde G^2}\mathbb{E}\sbra*{\tilde G^4}\le5L^6,
\end{align}
and therefore $\mathbb{E}\sbra*{\tilde G^6}=\mathrm{Var}(\tilde G^3)+\paren*{\mathbb{E}\sbra*{\tilde G^3}}^2\le50L^6$.

Hence, by Minkowski's inequality,
\begin{align}
    \paren*{\mathbb{E}\sbra*{G(u)^6}}^{1/6}\le\mathbb{E}\sbra*{G(u)}+\paren*{\mathbb{E}\sbra*{\tilde G(u)^6}}^{1/6}\le\paren*{\sqrt{\frac{89}{25}}+50^{1/6}}L\le3.81L .
\end{align}
Since $\Psi$ is odd and $u\overset{d}{=}-u$, we have $\mathbb{E}\sbra*{\Psi(u)^3}=0$.
Hence the Poincar\'e inequality for $\Psi^3$ and H\"older's inequality give
\begin{align}
    \mathbb{E}\sbra*{\Psi(u)^6}=\mathrm{Var}\paren*{\Psi(u)^3}\le9\mathbb{E}\sbra*{\Psi(u)^4G(u)^2}\le9\paren*{\mathbb{E}\sbra*{\Psi(u)^6}}^{2/3}\paren*{\mathbb{E}\sbra*{G(u)^6}}^{1/3}.
\end{align}
Since the left-hand side is finite by \eqref{eq:crude}, this inequality gives
\begin{align}
    \paren*{\mathbb{E}\sbra*{\Psi(u)^6}}^{1/6}\le3\paren*{\mathbb{E}\sbra*{G(u)^6}}^{1/6}\le11.43L\le\frac{23}{2}\nu^2H,
\end{align}
which completes the proof of the bound on $\mathbb{E}\sbra*{\Psi(u)^6}$.
\end{proof}

We now return to the algorithm.
Condition on $\mathcal{F}_t$, fix the iterate $x_t$, and write
\begin{align}
    g_t\coloneqq\nabla f(x_t),\quad
    q_t\coloneqq g_t^\top u_t,\quad
    \delta_t\coloneqq D_\nu f(x_t;u_t)-q_t.
\end{align}
Under \cref{ass:noise}, the algorithm uses $\tilde D_t=q_t+\delta_t+e_t/\nu$ and $x_{t+1}=x_t-h\tilde D_tu_t$.
By \eqref{eq:Phi_def}, $f(x_t\pm\nu u_t)=f(x_t)\pm\nu q_t+\Phi(\pm\nu u_t)$, hence
\begin{align}\label{eq:D_split}
    \delta_t=\frac{\Phi(\nu u_t)-\Phi(-\nu u_t)}{2\nu}=\frac1\nu\Psi(u_t),
    \qquad
    \Psi(z)\coloneqq\frac12\paren*{\Phi(\nu z)-\Phi(-\nu z)}.
\end{align}

We now combine these estimates into the one-step descent inequality.
All expectations below are conditional on $\mathcal{F}_t$.

\begin{prop}[Descent lemma]\label{prop:pointwise_descent}
    Suppose \cref{ass:pointwise,ass:noise} hold.
    For every constant step size $0<h\le\frac{1}{100H}$ and every $\nu>0$,
    \begin{align}\label{eq:pointwise_one_step}
        \mathbb{E}\sbra*{f(x_{t+1})\mid\mathcal{F}_t}
        \le f(x_t)-\frac{h}{2}\norm*{\nabla f(x_t)}^2+39h\nu^2H^2+28Hh^2\frac{\sigma^2}{\nu^2}.
    \end{align}
\end{prop}
\begin{proof}
By \eqref{eq:Phi_def} with $z=-h\tilde D_tu_t$, for which $g_t^\top z=-h\tilde D_tq_t$,
\begin{align}\label{eq:descent_identity}
    f(x_{t+1})=f(x_t)-\underbrace{h\tilde D_tq_t}_{\text{(I)}}+\underbrace{\Phi(-h\tilde D_tu_t)}_{\text{(II)}},
\end{align}
and we bound the conditional expectation of (I) from below and that of (II) from above.

\emph{(I):}
Since $\tilde D_t=q_t+\delta_t+e_t/\nu$, we have 
\begin{align}
    \mathbb{E}\sbra*{\tilde D_tq_t}=\mathbb{E}\sbra*{q_t^2}+\mathbb{E}\sbra*{\delta_tq_t}+\frac1\nu\mathbb{E}\sbra*{e_tq_t}.
\end{align}
Here $\mathbb{E}\sbra*{q_t^2}=\norm*{g_t}^2$, and since $q_t$ is a function of $u_t$, \eqref{eq:noise} gives $\mathbb{E}\sbra*{e_tq_t}=\mathbb{E}\sbra*{q_t \mathbb{E}\sbra*{e_t\mid\mathcal{F}_t,u_t}}=0$.
For $s\ge0$, let $f_s(x)\coloneqq\mathbb{E}[f(x+s u)]$ for $u\sim\mathcal{N}(0,I_d)$.
By symmetry of $u_t$ and Gaussian integration by parts,
\begin{align}
    \mathbb{E}\sbra*{D_\nu f(x_t;u_t)u_t}
    =\frac{1}{\nu}\mathbb{E}\sbra*{f(x_t+\nu u_t)u_t}
    =\nabla f_\nu(x_t).
\end{align}
Taking the inner product with $g_t$ gives $\mathbb{E}[\delta_t q_t]=g_t^\top(\nabla f_\nu(x_t)-g_t)$.
For $s>0$, Gaussian integration by parts gives $\partial_s f_s(x)=\mathbb{E}[u^\top\nabla f(x+s u)]=s\,\mathbb{E}[\Tr\nabla^2 f(x+s u)]$.
Differentiating the Gaussian density with respect to its center $x$ then yields
\begin{align}
    \partial_s\nabla f_s(x)=\mathbb{E}\sbra*{u\,\Tr\nabla^2 f(x+s u)}.
\end{align}
These differentiations are justified by the bounded Hessian, which implies at most quadratic growth of $f$, and by $\abs{\Tr\nabla^2 f}\le H$.
Since $\nabla f_s(x_t)\to g_t$ as $s\downarrow0$ by $H$-smoothness, we obtain
\begin{align}\label{eq:smoothed_cross}
    \begin{aligned}
    \abs{\mathbb{E}[\delta_t q_t]}
    &=\abs{g_t^\top\paren*{\nabla f_\nu(x_t)-g_t}}
      =\abs{\int_0^\nu g_t^\top\partial_s\nabla f_s(x_t)\,ds}\\
    &=\abs{\int_0^\nu\mathbb{E}\sbra*{q_t\,\Tr\nabla^2 f(x_t+s u_t)}\,ds}
      \le \int_0^\nu\mathbb{E}\sbra*{|q_t|\,|\Tr\nabla^2 f(x_t+s u_t)|}\,ds\\
    &\le \nu H\,\mathbb{E}|q_t|
      =\sqrt{\frac{2}{\pi}}\,\nu H\norm*{g_t}.
    \end{aligned}
\end{align}
The last equality uses $q_t=g_t^\top u_t\overset{d}{=}\norm*{g_t}Z$ conditional on $\mathcal{F}_t$, where $Z\sim\mathcal{N}(0,1)$ satisfies $\mathbb{E}|Z|=\sqrt{2/\pi}$.
With $xy\le\frac{x^2}{8}+2y^2$,
\begin{align}\label{eq:first_order}
    -h \mathbb{E}\sbra*{\tilde D_tq_t}\le-h\norm*{g_t}^2+\frac h8\norm*{g_t}^2+\frac{4}{\pi}h\nu^2H^2
    =-\frac{7h}{8}\norm*{g_t}^2+\frac{4}{\pi}h\nu^2H^2.
\end{align}

\emph{(II):}
Since the radius $\theta=-h\tilde D_t$ is a function of $u_t$ and $e_t$, \cref{lem:random_radius}, applied to $\Phi\in\mathcal{T}(H)$, gives $\mathbb{E}\sbra*{\abs{\Phi(-h\tilde D_tu_t)}}\le7Hh^2\paren*{\mathbb{E}\sbra*{\tilde D_t^6}}^{1/3}$.
By Minkowski's inequality,
\[
\paren*{\mathbb{E}\sbra*{\tilde D_t^6}}^{1/6}\le\paren*{\mathbb{E}\sbra*{q_t^6}}^{1/6}+\paren*{\mathbb{E}\sbra*{\delta_t^6}}^{1/6}+\frac1\nu\paren*{\mathbb{E}\sbra*{e_t^6}}^{1/6}.
\]
Since $q_t\sim\mathcal{N}(0,\norm*{g_t}^2)$, $\mathbb{E}\sbra*{q_t^6}=15\norm*{g_t}^6$; \cref{lem:fd_moments} applied to $\Phi$ and \eqref{eq:D_split} give $\paren*{\mathbb{E}\sbra*{\delta_t^6}}^{1/6}\le\frac{23}{2}\nu H$; and $\mathbb{E}\sbra*{e_t^6}\le\sigma^6$ by \eqref{eq:noise}.
Two applications of $(a+b)^2\le2a^2+2b^2$ give
\begin{align}
    \paren*{\mathbb{E}\sbra*{\tilde D_t^6}}^{1/3}
    \le2\cdot15^{1/3}\norm*{g_t}^2+4\paren*{\frac{23}{2}}^2\nu^2H^2+\frac{4\sigma^2}{\nu^2}
    \le4.94\norm*{g_t}^2+529\nu^2H^2+\frac{4\sigma^2}{\nu^2},
\end{align}
and multiplying by $7Hh^2$ and using $hH\le\frac1{100}$,
\begin{align}
    \mathbb{E}\sbra*{\abs{\Phi(-h\tilde D_tu_t)}}
    \le\frac{7}{20}h\norm*{g_t}^2+37.1 h\nu^2H^2+28Hh^2\frac{\sigma^2}{\nu^2} .
\end{align}

Substituting the bounds on (I) and (II) into \eqref{eq:descent_identity} gives
\begin{align}
    \mathbb{E}\sbra*{f(x_{t+1})\mid\mathcal{F}_t}
    \le f(x_t)-h\norm*{g_t}^2\paren*{1-\frac18-\frac{7}{20}}+\paren*{\frac{4}{\pi}+37.1}h\nu^2H^2+28Hh^2\frac{\sigma^2}{\nu^2},
\end{align}
which implies \eqref{eq:pointwise_one_step}, since $1-\frac18-\frac7{20}=\frac{21}{40}\ge\frac12$ and $\frac{4}{\pi}+37.1<39$.
\end{proof}

All total expectations below are finite.
Indeed, since $f\ge f^*$, taking total expectations in \eqref{eq:pointwise_one_step} gives 
\[
\mathbb{E}\sbra*{f(x_{t+1})}-f^*+\frac h2\mathbb{E}\sbra*{\norm*{\nabla f(x_t)}^2}\le\mathbb{E}\sbra*{f(x_t)}-f^*+39h\nu^2H^2+28Hh^2\frac{\sigma^2}{\nu^2}
\]
with every term in $[0,\infty]$, and induction on $t$ from $f(x_0)<\infty$ shows that all of them are finite.

\begin{proof}[Proof of \cref{thm:stationary_convergence}]
Take total expectations in \eqref{eq:pointwise_one_step}, sum over $t=0,\dots,T-1$, and use $\mathbb{E}\sbra*{f(x_T)}\ge f^*$:
\begin{align}
    \frac{h}{2}\sum_{t=0}^{T-1}\mathbb{E}\sbra*{\norm*{\nabla f(x_t)}^2}
    \le f(x_0)-f^*+T\paren*{39h\nu^2H^2+28Hh^2\frac{\sigma^2}{\nu^2}}.
\end{align}
Dividing by $hT/2$ and bounding the minimum by the average gives
\begin{align}
    \min_{0\le t<T}\mathbb{E}\sbra*{\norm*{\nabla f(x_t)}^2}
    \le\frac{2\paren*{f(x_0)-f^*}}{hT}+78\nu^2H^2+56Hh\frac{\sigma^2}{\nu^2},
\end{align}
which is \eqref{eq:stationary_convergence_pointwise}.
\end{proof}

\begin{proof}[Proof of \cref{thm:main_convergence}]
Inserting the PL inequality \eqref{eq:pl} into \eqref{eq:pointwise_one_step} and taking total expectations gives
\begin{align}
    \mathbb{E}\sbra*{f(x_{t+1})-f^*}\le(1-\mu h) \mathbb{E}\sbra*{f(x_t)-f^*}+39h\nu^2H^2+28Hh^2\frac{\sigma^2}{\nu^2}.
\end{align}
Since $f$ is $H$-smooth by \cref{ass:pointwise}, we have $f^*\le f\paren*{x-\frac1H\nabla f(x)}\le f(x)-\frac{1}{2H}\norm*{\nabla f(x)}^2$ for every $x$.
Comparing this with \eqref{eq:pl} at a point with $f(x)>f^*$ gives $\mu\le H$, and hence $0<1-\mu h<1$ for $h\le\frac{1}{100H}$.
Iterating and summing the geometric series yields
\begin{align}
    \mathbb{E}\sbra*{f(x_t)-f^*}\le(1-\mu h)^t\paren*{f(x_0)-f^*}+\frac1\mu\paren*{39\nu^2H^2+28Hh\frac{\sigma^2}{\nu^2}},
\end{align}
which is \eqref{eq:main_recurrence_pointwise}.
\end{proof}

\begin{proof}[Proof of \cref{cor:complexity}]
\emph{(i)} The choice $\nu^2=\frac{\epsilon}{312H^2}$ gives $78\nu^2H^2=\frac\epsilon4$, and $h\le\frac{\epsilon^2}{8\cdot10^4H^3\sigma^2}$ gives
\begin{align}
    56Hh\frac{\sigma^2}{\nu^2}=\frac{17472H^3h\sigma^2}{\epsilon}\le\frac\epsilon4.
\end{align}
Since $T\ge\frac{4\Delta}{h\epsilon}$ gives $\frac{2\Delta}{hT}\le\frac\epsilon2$, \eqref{eq:stationary_convergence_pointwise} yields the claim, and $\frac{4\Delta}{h\epsilon}=\max\bigl\{\frac{400H\Delta}{\epsilon},\frac{3.2\cdot10^5H^3\sigma^2\Delta}{\epsilon^3}\bigr\}$.

\emph{(ii)} The choice $\nu^2=\frac{\mu\epsilon}{156H^2}$ gives $\frac{39}{\mu}\nu^2H^2=\frac\epsilon4$, and $h\le\frac{\mu^2\epsilon^2}{2\cdot10^4H^3\sigma^2}$ gives
\begin{align}
    \frac{28}{\mu}Hh\frac{\sigma^2}{\nu^2}=\frac{4368H^3h\sigma^2}{\mu^2\epsilon}\le\frac\epsilon4.
\end{align}
Since $(1-\mu h)^T\Delta\le e^{-\mu hT}\Delta\le\frac\epsilon2$ for $T\ge\frac{1}{\mu h}\log\frac{2\Delta}{\epsilon}$, \eqref{eq:main_recurrence_pointwise} yields the claim, and $\frac{1}{\mu h}=\max\bigl\{\frac{100H}{\mu},\frac{2\cdot10^4H^3\sigma^2}{\mu^3\epsilon^2}\bigr\}$.
\end{proof}

\section{Proofs for \texorpdfstring{\cref{sec:application}}{the Twisted Valley Section}} \label{app:application_proofs}

This section provides the proofs of \cref{prop:valleypl,prop:no_envelope}.
Throughout, we write
\begin{align}
    b(t)\coloneqq(1-t^2)_+^3,\qquad
    \beta(t)\coloneqq\frac{1}{1+t^2},\qquad
    \psi(x)\coloneqq x_d-\beta(x_d)\Lambda(x).
\end{align}
With this notation, $\Lambda(x)=a\sum_{k=2}^{d-1}\sin(\omega x_k)  b(x_1-k)$ and $f=\psi^2+\frac{\kappa}{2}x_1^2$ in \eqref{eq:twisted_valley}.
With $\mu_0\coloneqq2\bigl(1-\frac{3\sqrt3}{4}a\bigr)^2$, the PL constant of \cref{prop:valleypl} is $\mu=\min\{\mu_0-8a^2,\kappa/4\}$.
The constant $H$ of \cref{prop:valleypl} is
\begin{align}\label{eq:twisted_constants}
    H\coloneqq2\sbra*{\paren*{1+\tfrac{3\sqrt3}{4}a}^2+G_{a,\omega}^2}+2\sbra*{\tfrac{K_{a,\omega}}{2}+G_{a,\omega}+2a+2a\paren*{K_{a,\omega}+\tfrac{3\sqrt3}{4}G_{a,\omega}+4a}}+\kappa,
\end{align}
where $G_{a,\omega}\coloneqq a\sqrt{12+2\omega^2}$ and $K_{a,\omega}\coloneqq2a\paren*{6+\tfrac72\omega+\omega^2}$.

The following lemmas describe the properties of the functions $b$ and $\beta$.
\begin{lemm}[Properties of $b$]\label{lem:bump}
    The function $b$ belongs to $C^2(\mathbb{R})$, satisfies $0\le b\le1$, $b(0)=1$, and $b(t)=0$ for $\abs{t}\ge1$, and $\sup\abs{b'}=\frac{96}{25\sqrt5}$ and $\sup\abs{b''}=6$.
\end{lemm}
\begin{proof}
On $\abs{t}<1$, $b'(t)=-6t(1-t^2)^2$ and $b''(t)=(1-t^2)(30t^2-6)$.
Both vanish at $t=\pm1$, which shows $b\in C^2(\mathbb{R})$.
The derivative of $b'$ is $6(1-t^2)(5t^2-1)$, which gives $\sup\abs{b'}=\abs{b'(1/\sqrt5)}=\frac{96}{25\sqrt5}$.
Since the derivative of $b''$ is $24t(3-5t^2)$, we obtain
\begin{align}
\sup\abs{b''}=\max\{\abs{b''(0)},\abs*{b''(\sqrt{3/5})}\}=\max\{6,\tfrac{24}{5}\}=6.
\end{align}
\end{proof}

\begin{lemm}[Properties of $\beta$]\label{lem:profile}
    The function $\beta$ satisfies, for all $t\in\mathbb{R}$,
    \begin{align}\label{eq:beta_bounds}
        0<\beta(t)\le1, &\qquad \abs{t\beta(t)}\le\tfrac12,\\
        \abs{\beta'(t)}\le\tfrac{3\sqrt3}{8}, &\qquad \abs{t\beta'(t)}\le\tfrac12,\\
        \abs{\beta''(t)}\le2, &\qquad \abs{t\beta''(t)}\le1 .
    \end{align}
\end{lemm}
\begin{proof}
With $w\coloneqq t^2$, the derivatives are $\beta'(t)=-2t/(1+w)^2$ and $\beta''(t)=(6w-2)/(1+w)^3$.
The function $t\mapsto2t/(1+t^2)^2$ is maximized at $t=1/\sqrt3$, where it equals $\frac{3\sqrt3}{8}$; and $\abs{6w-2}\le2+6w\le2(1+w)^3$.
Next, $\abs{t\beta(t)}=\sqrt w/(1+w)\le\frac12$ and $\abs{t\beta'(t)}=2w/(1+w)^2\le\frac12$, both by $2\sqrt w\le1+w$.
Finally, $\abs{t\beta''(t)}=\sqrt w  \abs{6w-2}/(1+w)^3$.
For $w\ge\frac13$, $\sqrt w  (6w-2)\le6w^{3/2}\le3w+3w^2\le(1+w)^3$ by the AM--GM inequality.
For $w\le\frac13$, the function $w\mapsto\sqrt w  (2-6w)$ is maximized at $w=\frac19$, which gives $\sqrt w  (2-6w)\le\frac49\le(1+w)^3$.
\end{proof}

\begin{lemm}\label{lem:Lambda_bounds}
    For $x\in\mathbb{R}^d$ let $I(x_1)\coloneqq\{k\in\{2,\dots,d-1\}:\abs{x_1-k}<1\}$, a set with at most two elements.
    Then $\Lambda\in C^2(\mathbb{R}^d)$, $\partial_j\Lambda(x)=0$ and $\partial_{ij}\Lambda(x)=0$ for all $i$ whenever $j\notin\{1\}\cup I(x_1)$, and
    \begin{align}\label{eq:Lambda_bounds}
        \abs{\Lambda(x)}\le2a,\qquad \norm*{\nabla\Lambda(x)}\le G_{a,\omega},\qquad \tnorm{\nabla^2\Lambda(x)}\le K_{a,\omega} .
    \end{align}
\end{lemm}
\begin{proof}
Since $b\in C^2$ and $b(x_1-k)=0$ unless $k\in I(x_1)$, only the terms with $k\in I(x_1)$ contribute to $\Lambda$ and to its derivatives at $x$, which gives the support statement.
For $k\in I(x_1)$,
\begin{align}
    \partial_1\Lambda&=a\sum_{k\in I(x_1)}\sin(\omega x_k)  b'(x_1-k),&
    \partial_k\Lambda&=a\omega\cos(\omega x_k)  b(x_1-k),\\
    \partial_{11}\Lambda&=a\sum_{k\in I(x_1)}\sin(\omega x_k)  b''(x_1-k),&
    \partial_{1k}\Lambda&=a\omega\cos(\omega x_k)  b'(x_1-k),\\
    \partial_{kk}\Lambda&=-a\omega^2\sin(\omega x_k)  b(x_1-k),&
    \partial_{kl}\Lambda&=0\quad(k\ne l).
\end{align}
Using $\abs{I(x_1)}\le2$, \cref{lem:bump}, and $\frac{96}{25\sqrt5}<1.72$, we get $\abs{\Lambda}\le2a$ and $$\norm*{\nabla\Lambda}^2\le(2a\cdot1.72)^2+2(a\omega)^2\le a^2(12+2\omega^2)=G_{a,\omega}^2.$$
Since the trace norm is a norm on symmetric matrices, $\tnorm{e_ie_i^\top}=1$, and $\tnorm{e_ie_j^\top+e_je_i^\top}=2$ for $i\ne j$, we obtain
\begin{align}
    \tnorm{\nabla^2\Lambda}\le\sum_{i,j}\abs{\partial_{ij}\Lambda}\le2a\cdot6+4a\omega\cdot1.72+2a\omega^2\le K_{a,\omega},
\end{align}
which gives the desired bound.
\end{proof}
We now prove \cref{prop:valleypl}.

\begin{proof}[Proof of \cref{prop:valleypl}]
\emph{(i)}
By \cref{lem:Lambda_bounds} and the smoothness of $\beta$, $\psi\in C^2(\mathbb{R}^d)$ and hence $f\in C^2(\mathbb{R}^d)$.

Fix $x_1,\dots,x_{d-1}$.
Then 
$$\partial_d\psi=1-\beta'(x_d)\Lambda(x)\ge1-\frac{3\sqrt3}{8}\cdot2a=\sqrt{\frac{\mu_0}{2}}>0,$$
and hence $\psi$ is strictly increasing in $x_d$.
Moreover, since $\abs{\beta\Lambda}\le2a$, $\psi>0$ for $x_d>2a$ and $\psi<0$ for $x_d<-2a$.
Hence, for each fixed $(x_1,\dots,x_{d-1})$, the equation $\psi(x)=0$ has exactly one solution $x_d$, and this solution lies in $[-2a,2a]$.
Since $\psi\in C^2(\mathbb{R}^d)$ and $\partial_d\psi>0$, the implicit function theorem shows that this solution depends continuously on $(x_1,\dots,x_{d-1})$.
Therefore the valley floor, which is the zero set of $\psi$, is the graph of a continuous function of $(x_1,\dots,x_{d-1})$ with values in $[-2a,2a]$.
Finally, $f\ge0$ with equality if and only if $\psi=0$ and $x_1=0$, and $\Lambda=0$ when $x_1=0$ because $b(-k)=0$ for $k\ge2$; hence the minimizers are the points with $x_1=0$ and $x_d=0$, and $f^*=0$.

\emph{(ii)}
Since $\nabla\psi=(1-\beta'\Lambda)  e_d-\beta\nabla\Lambda$ and $\nabla\Lambda\perp e_d$ because $\Lambda$ does not depend on $x_d$,
\begin{align}\label{eq:twisted_grad_psi}
    \norm*{\nabla\psi}^2=(1-\beta'\Lambda)^2+\beta^2\norm*{\nabla\Lambda}^2
    \in\sbra*{\tfrac{\mu_0}{2},\;\paren*{1+\tfrac{3\sqrt3}{4}a}^2+G_{a,\omega}^2},
\end{align}
where the lower bound uses $(\partial_d\psi)^2=(1-\beta'\Lambda)^2\ge\mu_0/2$, and the upper bound uses $\abs{\beta'\Lambda}\le\frac{3\sqrt3}{4}a$, $\beta\le1$, and \eqref{eq:Lambda_bounds}.
Since $\nabla f=2\psi\nabla\psi+\kappa x_1e_1$,
\begin{align}
    \norm*{\nabla f}^2
    &=4\psi^2\norm*{\nabla\psi}^2+4\kappa x_1\psi \partial_1\psi+\kappa^2x_1^2\\
    &\ge4\psi^2(\partial_d\psi)^2+\paren*{2\psi \partial_1\psi+\kappa x_1}^2\\
    &\ge2\mu_0\psi^2+\tfrac{\kappa^2}{4}x_1^2-\tfrac43\psi^2(\partial_1\psi)^2,
\end{align}
where the last step uses $(A+B)^2\ge\frac14B^2-\frac13A^2$.
By \cref{lem:bump}, $\abs{\partial_1\psi}=\beta\abs{\partial_1\Lambda}\le2a\sup\abs{b'}=\frac{192}{25\sqrt5}a<3.44a$.
Hence $\frac43\psi^2(\partial_1\psi)^2<\frac43(3.44a)^2\psi^2<16a^2\psi^2$ and
\begin{align}
    \norm*{\nabla f}^2\ge(2\mu_0-16a^2)\psi^2+\tfrac{\kappa^2}{4}x_1^2\ge2\mu\paren*{\psi^2+\tfrac{\kappa}{2}x_1^2}=2\mu(f-f^*)
\end{align}
with $\mu=\min\{\mu_0-8a^2,\kappa/4\}$, which is \eqref{eq:pl}.
The constant $\mu$ is positive because $\kappa>0$ and because $a<\frac{4}{8+3\sqrt3}$ gives $1-\frac{3\sqrt3}{4}a>2a$, that is, $\mu_0>8a^2$.

Moreover, we have 
$$\nabla^2f=2\nabla\psi\nabla\psi^\top+2\psi\nabla^2\psi+\kappa e_1e_1^\top$$ 
and
\begin{align}\label{eq:twisted_hess_psi}
    \nabla^2\psi=
    -\beta  \nabla^2\Lambda
    -\beta'\paren*{\nabla\Lambda  e_d^\top+e_d\nabla\Lambda^\top}
    -\beta''\Lambda  e_de_d^\top .
\end{align}
The middle matrix has the nonzero eigenvalues $\pm\norm*{\nabla\Lambda}$, and its trace norm is therefore at most $2G_{a,\omega}$ by \eqref{eq:Lambda_bounds}.
Hence
\begin{align}
    \tnorm{\nabla^2\psi}\le\beta K_{a,\omega}+2\abs{\beta'}G_{a,\omega}+2a\abs{\beta''}.
\end{align}
Together with $\abs{\psi}\le\abs{x_d}+\beta\abs{\Lambda}\le\abs{x_d}+2a$ and \eqref{eq:beta_bounds},
\begin{align}
    \abs{\psi}  \tnorm{\nabla^2\psi}
    &\le\paren*{\abs{x_d\beta}K_{a,\omega}+2\abs{x_d\beta'}G_{a,\omega}+2a\abs{x_d\beta''}}+2a\paren*{\beta K_{a,\omega}+2\abs{\beta'}G_{a,\omega}+2a\abs{\beta''}}\\
    &\le\paren*{\tfrac{K_{a,\omega}}{2}+G_{a,\omega}+2a}+2a\paren*{K_{a,\omega}+\tfrac{3\sqrt3}{4}G_{a,\omega}+4a},
\end{align}
where $\beta$ and its derivatives are evaluated at $x_d$.
Combining this with \eqref{eq:twisted_grad_psi} gives $\tnorm{\nabla^2f}\le2\norm*{\nabla\psi}^2+2\abs{\psi}\tnorm{\nabla^2\psi}+\kappa\le H$, which is \eqref{eq:pointwise_trace_norm}.
\end{proof}

The following lemma relates a two-sided envelope to the trace norm.
\cref{subsec:envelope_comparison} uses it to show that a two-sided envelope condition implies \cref{ass:pointwise}.

\begin{lemm}[A common envelope bounds the trace norm]\label{lem:envelope_implies_pointwise}
    Let $A\succeq0$ and let $B$ be symmetric with $-A\preceq B\preceq A$. Then $\tnorm{B}\le\Tr(A)$.
\end{lemm}
\begin{proof}
Write $B=B_+-B_-$ with $B_\pm\succeq0$ and $B_+B_-=0$, and let
$P_\pm$ be the orthogonal projectors onto the ranges of $B_\pm$.
These ranges are orthogonal, hence $P_++P_-\preceq I_d$. Since $A\succeq0$, $A\succeq B$, and
$A\succeq-B$,
\begin{align}
    \Tr(A)
    &\ge\Tr(P_+AP_+)+\Tr(P_-AP_-)
     \ge\Tr(P_+BP_+)+\Tr(P_-(-B)P_-)\\
    &=\Tr(B_+)+\Tr(B_-)=\tnorm{B},
\end{align}
which proves the lemma.
\end{proof}

We now prove the two-sided bound on the trace of a common envelope on the Twisted Valley.
\begin{proof}[Proof of \cref{prop:no_envelope}]
\emph{(i)}
Let $K$ be the set of integers $k\in\{2,\dots,d-1\}$ with $\abs{k-x_1}\le\rho$.
If $[x_1-\rho,x_1+\rho]\supseteq[2,d-1]$, then $\abs{K}=d-2$.
Otherwise $x_1-\rho\ge2$ or $x_1+\rho\le d-1$, and since $2\le x_1\le d-1$ the set $[x_1-\rho,x_1+\rho]\cap[2,d-1]$ contains $[x_1-\rho,x_1]$ or $[x_1,x_1+\rho]$, an interval of length $\rho$, which contains at least $\lfloor\rho\rfloor$ integers.
Hence $\abs{K}\ge\min\{\lfloor\rho\rfloor,d-2\}$, which is positive since $\rho\ge1$ and $d\ge4$.

Fix $k\in K$ and let $y\in\mathbb{R}^d$ be the point with $y_1=k$, with $y_k$ the point of $\frac{\pi}{\omega}\mathbb{Z}$ closest to $x_k$, with $y_d=0$, and with $y_j=x_j$ for the remaining $j$.
Then
\begin{align}
    \norm*{y-x}^2=(k-x_1)^2+(y_k-x_k)^2+x_d^2\le\rho^2+\frac{\pi^2}{4\omega^2}+x_d^2=r^2.
\end{align}
The hypothesis therefore gives $\nabla^2f(y)\preceq A$.

Since $b(k-j)=0$ for every integer $j\ne k$ and $b(0)=1$, $b'(0)=0$, we have $\Lambda(y)=a\sin(\omega y_k)=0$, $\partial_1\Lambda(y)=a\sin(\omega y_k)b'(0)=0$, $\partial_k\Lambda(y)=a\omega\cos(\omega y_k)=\pm a\omega$, and $\partial_j\Lambda(y)=0$ for the remaining $j$.
Hence, we obtain $\psi(y)=y_d-\beta(0)\Lambda(y)=0$, $\partial_d\psi(y)=1-\beta'(0)\Lambda(y)=1$, and $\nabla\psi(y)=e_d\mp a\omega e_k$.
Because $\psi(y)=0$, the Hessian of $f=\psi^2+\frac\kappa2x_1^2$ at $y$ is
\begin{align}
    \nabla^2f(y)=2\nabla\psi(y)\nabla\psi(y)^\top+\kappa e_1e_1^\top,
    \qquad
    e_k^\top\nabla^2f(y)e_k=2a^2\omega^2 .
\end{align}
The relation $\nabla^2f(y)\preceq A$ gives $A_{kk}\ge e_k^\top\nabla^2f(y)e_k=2a^2\omega^2$.
Since $\nabla^2f(y)\succeq0$ and the same relation gives $A_{jj}\ge0$ for every $j$, we obtain
\begin{align}
\Tr(A)\ge\sum_{k\in K}A_{kk}\ge2a^2\omega^2\abs{K},
\end{align}
which is \eqref{eq:no_envelope}.

\emph{(ii)}
Let
\begin{align}
    J\coloneqq\{1,d\}\cup\{k\in\{2,\dots,d-1\}:\abs{k-x_1}<r+1\}
\end{align}
and $P_J\coloneqq\sum_{j\in J}e_je_j^\top$.
Since the open interval $(x_1-r-1,x_1+r+1)$ contains at most $2r+3$ integers, we have $\abs{J}\le\min\{2r+5,d\}$.
Let $\norm*{y-x}\le r$.
By \cref{lem:Lambda_bounds}, $\partial_j\Lambda(y)=0$ and $\partial_{ij}\Lambda(y)=0$ for all $i$ whenever $j\notin\{1\}\cup I(y_1)$; since $\psi=y_d-\beta(y_d)\Lambda$ and $f=\psi^2+\frac\kappa2y_1^2$, every row and column of $\nabla^2f(y)$ outside $\{1,d\}\cup I(y_1)$ vanishes, and $I(y_1)\subseteq J$ because $\abs{y_1-k}<1$ implies $\abs{k-x_1}<1+r$; hence $\nabla^2f(y)=P_J\nabla^2f(y)P_J$.
By \cref{prop:valleypl}, $\opnorm{\nabla^2f(y)}\le\tnorm{\nabla^2f(y)}\le H$.
Hence, for every $z\in\mathbb{R}^d$, we have
\begin{align}
    \abs{z^\top\nabla^2f(y)z}=\abs{(P_Jz)^\top\nabla^2f(y)(P_Jz)}\le H\norm*{P_Jz}^2=Hz^\top P_Jz.
\end{align}
Thus $A\coloneqq HP_J$ satisfies $-A\preceq\nabla^2f(y)\preceq A$ for all such $y$, and $\Tr(A)=H\abs{J}\le H\min\{2r+5,d\}$.
\end{proof}

\section{Comparison with Baselines on the Twisted Valley} \label{app:twisted_baselines}

\begin{figure}[t]
    \centering
    \includegraphics[width=\linewidth]{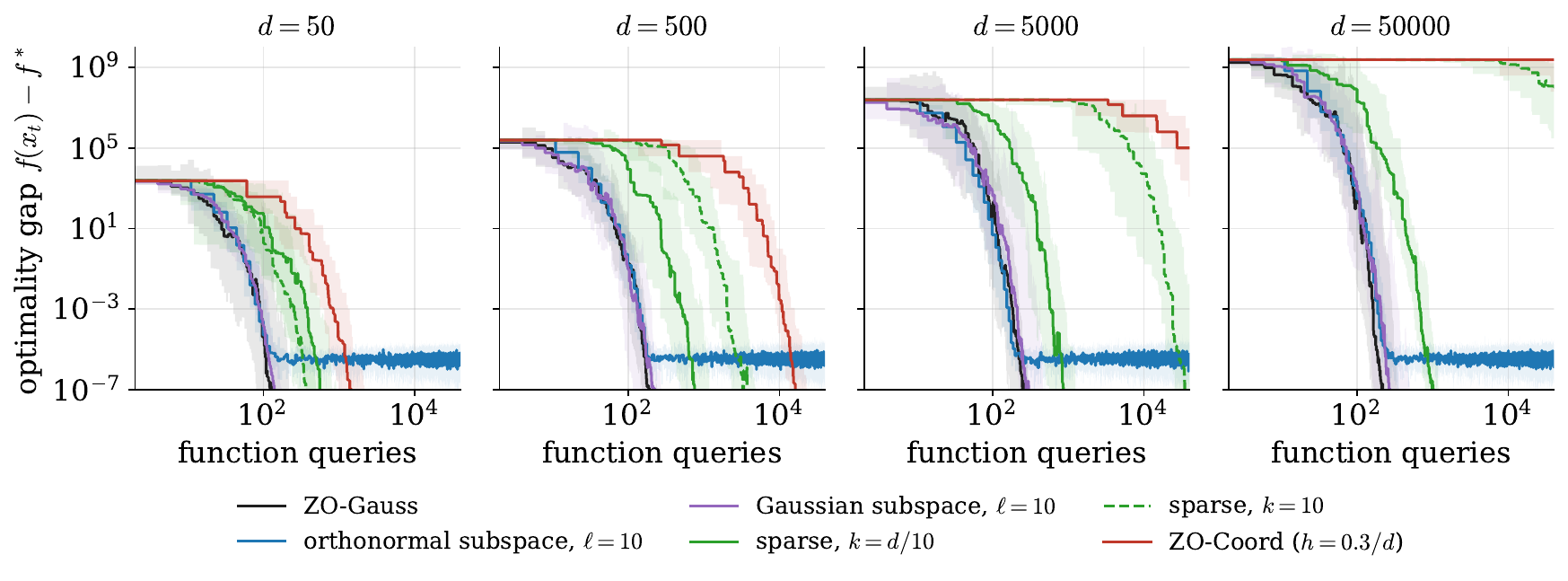}
    \caption{\textbf{Baselines on the Twisted Valley.} We compare ZO-Gauss, ZO-Coord, the orthonormal subspace method of \citet{kozak2023zeroth}, the Gaussian subspace method of \citet{nozawa2025zeroth}, and the random-mask sparse perturbation \citep{liu2025sparse} on the instances of \cref{fig:twisted_gauss} with the same initial points and $\nu$. The step sizes are given in the text. At each query budget, the curves show the median gap of the last completed iterate over $20$ runs. The bands span the $10$th to $90$th percentiles.}
    \label{fig:twisted_baselines}
\end{figure}

In this section, we compare ZO-Gauss with two random subspace methods, sparse perturbations on random subsets of coordinates, and single-coordinate probing (ZO-Coord) on the Twisted Valley (\cref{sec:experiments_twisted}).
For each choice of probing directions, we examine how the number of queries needed to reach a given optimality gap varies with $d$, up to a common budget of $2T=4\times10^4$ function queries.
In \cref{sec:experiments_twisted}, we use $h=5\times10^{-4}$ for ZO-Gauss and $h=\frac{0.03}{d}$ for ZO-Coord to illustrate how convergence varies with dimension.
For the baseline comparison on the same instances, a grid search selects $h=0.3$ for ZO-Gauss at every tested dimension, and we set $h=\frac{0.3}{d}$ for ZO-Coord.

The orthonormal subspace method of \citet{kozak2023zeroth} uses the directions for spherical smoothing from their Example~2.2 in Algorithm~1.
At each iteration, it draws $\ell=10$ independent standard Gaussian vectors in $\mathbb{R}^d$ and forms their thin QR factorization with positive diagonal entries in $R$.
With $q_{t,j}$ denoting column $j$ of $Q$, its update is
\[
    x_{t+1} = x_t - h\sum_{j=1}^{\ell}
    \frac{f(x_t+\nu p_{t,j})-f(x_t)}{\nu}\,p_{t,j},
    \qquad p_{t,j}=\sqrt{\frac{d}{\ell}}\,q_{t,j}.
\]
Each update costs $\ell+1=11$ queries because the $\ell$ forward differences share one evaluation of $f(x_t)$.

The Gaussian subspace method of \citet{nozawa2025zeroth} (Algorithm~2) draws a matrix $P_t\in\mathbb{R}^{d\times\ell}$ with independent standard Gaussian entries and an independent vector $u_t\sim\mathcal{N}(0,I_\ell)$ at each iteration, with $\ell=10$.
Its two-query update is
\[
    x_{t+1} = x_t - h\,\frac{f(x_t+\delta_t)-f(x_t-\delta_t)}{2\nu}\,P_tu_t,
    \qquad \delta_t=\frac{\nu}{\sqrt{d}}\,P_tu_t.
\]

The sparse perturbation baseline draws a set $S_t$ uniformly from the $k$-element subsets of $\{1,\ldots,d\}$ at each iteration. We use $k=10$ and $k=d/10$.
Its direction $u_{S_t}\in\mathbb{R}^d$ has independent standard Gaussian entries on $S_t$ and zeros elsewhere. Its two-query update is
\[
    x_{t+1} = x_t - h\,\frac{d}{k}\,
    \frac{f(x_t+\nu u_{S_t})-f(x_t-\nu u_{S_t})}{2\nu}\,u_{S_t}.
\]
This baseline follows the random masking used in R-MeZO by \citet{liu2025sparse}. Their Sparse MeZO selects parameters below a magnitude threshold and would leave the largest coordinate $x_1$ fixed in this experiment.

The orthonormal subspace method uses the same step size as ZO-Gauss at every tested dimension.
For sparse perturbations and Gaussian subspaces, we minimize the median final gap over the grid $\{10^{-4},3\times10^{-4},\dots,1\}$ scaled by $\frac{k}{d}$ and $\frac{\sqrt{d}}{\ell}$, respectively.

\Cref{fig:twisted_baselines} shows the median optimality gap versus the number of function queries.
At every tested dimension, ZO-Gauss and the two random subspace methods reach a median gap of $10^{-5}$ in comparable numbers of queries.
Both sparse perturbation variants and ZO-Coord make slower progress toward this target.
ZO-Gauss and the Gaussian subspace method also reach $10^{-12}$, while the orthonormal subspace method finishes with median gaps between $1.9\times10^{-6}$ and $4.9\times10^{-6}$.
ZO-Gauss achieves this performance with full-dimensional Gaussian probes and no explicit subspace projection.
Its behavior across dimensions supports our theoretical prediction that ZO-Gauss can achieve a dimension-independent contraction factor on the Twisted Valley (\cref{thm:main_convergence,prop:valleypl}).

\section{Empirical Diagnostic: Hessian Spectra of the Adapted Models} \label{subsec:vit_spectrum}

\begin{figure}[t]
    \centering
    \includegraphics[width=0.85\linewidth]{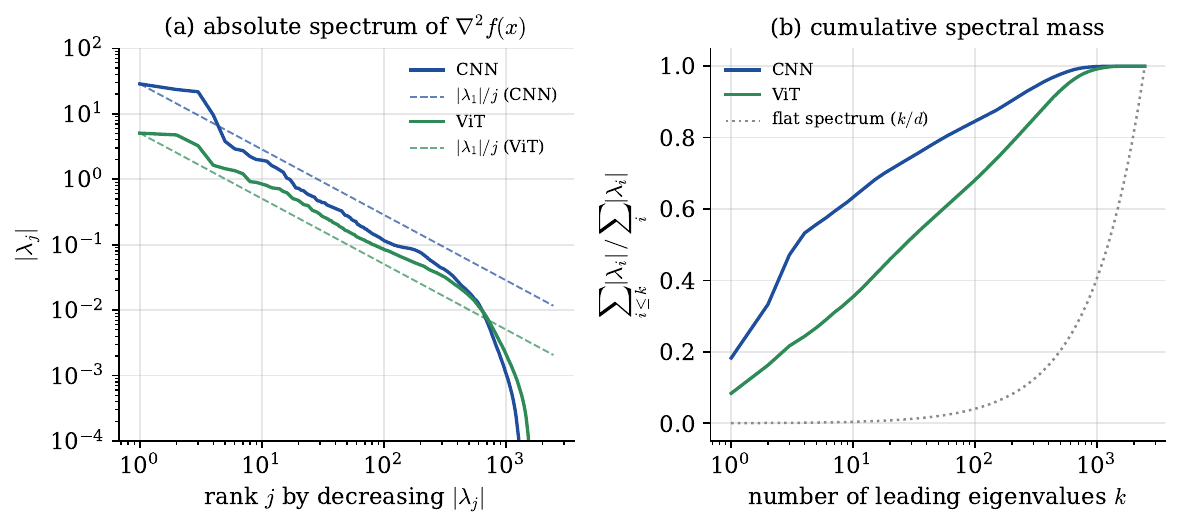}
    \caption{\textbf{Absolute spectrum and cumulative spectral mass} of the Hessian at the final ZO-Gauss iterate ($4000$ queries, $d=2453$). Dashed lines show $\abs{\lambda_1}/j$ and the dotted line shows the cumulative mass of a flat spectrum.}
    \label{fig:vision_spectrum}
\end{figure}

\begin{figure}[t]
    \centering
    \includegraphics[width=0.9\linewidth]{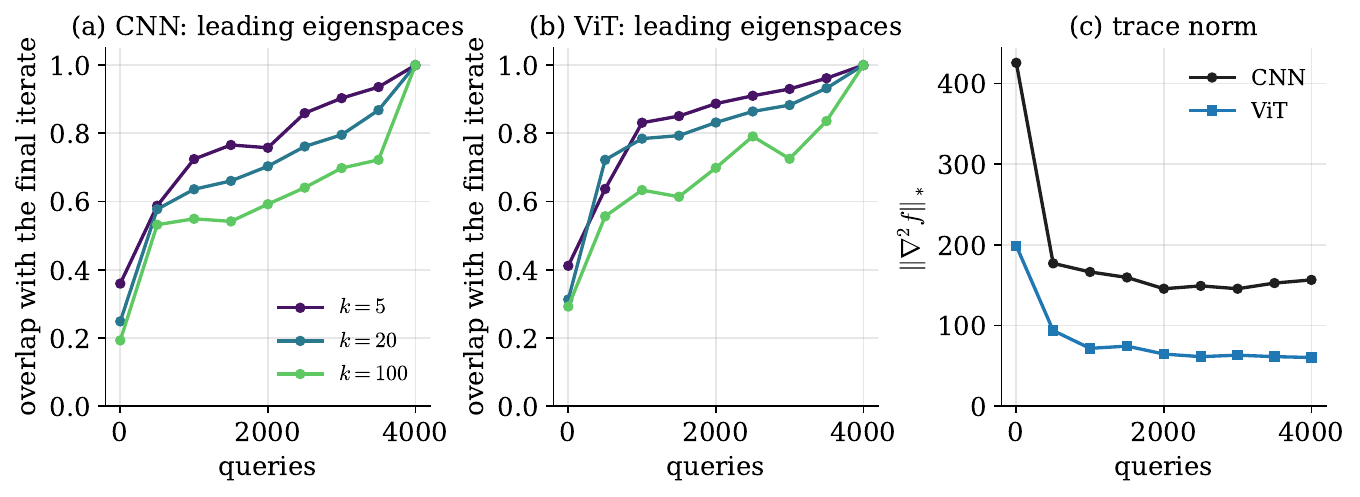}
    \caption{\textbf{Curvature along one ZO-Gauss run per model.} (a, b) Eigenspace overlap $\norm*{U_z^\top U_x}_{\mathrm F}^2/k$ between iterate $z$ and the final iterate $x$. The columns of $U_z$ are orthonormal eigenvectors for the $k$ largest Hessian eigenvalues in absolute value. (c) Hessian trace norm.}
    \label{fig:vision_trajectory}
\end{figure}

For the CNN and ViT of \cref{subsec:vision} ($d=2453$), we compute the exact Hessian of the loss on the $2000$ target training images by automatic differentiation.
We sample one ZO-Gauss run per model every $500$ queries from initialization to $4000$ queries.

\Cref{fig:vision_spectrum} shows the Hessian eigenvalue magnitudes at the final iterate for each model.
Neither spectrum has a clear gap, and both Hessians are indefinite.
The ratio of trace norm to operator norm is $5.5$ for the CNN and $11.9$ for the ViT (a flat absolute spectrum gives $d=2453$).
The leading $56$ and $218$ eigenvalues, respectively, account for $80\%$ of the absolute spectral mass.

The overlap between the leading five-dimensional eigenspaces at $500$ and $4000$ queries is $0.59$ for the CNN and $0.64$ for the ViT (\cref{fig:vision_trajectory}).
Across checkpoints in this interval, the trace norm ranges from $145$ to $177$ for the CNN and from $60$ to $94$ for the ViT.
These results show that the leading Hessian eigenspace changed in both models during the observed ZO-Gauss runs.

\section{Details of the CIFAR-10 Experiment} \label{app:dimension}

\subsection{Setup} \label{app:vision_setup}

\begin{table}[htbp]
    \centering
    \setlength{\belowcaptionskip}{6pt}
    \caption{\textbf{Adapter width sweep.} Median final training loss and target test accuracy over five seeds, selected step sizes $h$, and norms of the exact Hessian of the training loss at initialization and at the final ZO-Gauss iterate.}
    \label{tab:vision_dimension}
    \small
    \setlength{\tabcolsep}{4.5pt}
    \begin{tabular}{llrrrrrrrr}
        \toprule
        & & \multicolumn{2}{c}{ZO-Gauss} & \multicolumn{2}{c}{ZO-Coord} & \multicolumn{2}{c}{$\tnorm{\nabla^2f}$} & \multicolumn{2}{c}{$\opnorm{\nabla^2f}$} \\
        \cmidrule(lr){3-4}\cmidrule(lr){5-6}\cmidrule(lr){7-8}\cmidrule(lr){9-10}
        Model & $r$ / $d$ & loss / acc & $h$ & loss / acc & $h$ & $x_0$ & $x_T$ & $x_0$ & $x_T$ \\
        \midrule
        CNN & 2 / 647   & 0.86 / 65.6\% & $3\times10^{-3}$ & 0.92 / 64.3\% & $10^{-3}$ & 171 & 114 & 26.5 & 29.6 \\
            & 8 / 1421  & 0.90 / 64.4\% & $3\times10^{-3}$ & 1.05 / 59.4\% & $10^{-3}$ & 330 & 140 & 42.9 & 31.2 \\
            & 16 / 2453 & 0.91 / 63.7\% & $3\times10^{-3}$ & 1.05 / 54.3\% & $3\times10^{-4}$ & 426 & 156 & 36.7 & 28.6 \\
            & 32 / 4517 & 0.91 / 64.2\% & $10^{-3}$        & 1.21 / 50.7\% & $3\times10^{-4}$ & 556 & 177 & 42.6 & 33.9 \\
            & 64 / 8645 & 0.89 / 65.1\% & $10^{-3}$        & 1.41 / 49.3\% & $3\times10^{-4}$ & 1001 & 220 & 37.0 & 36.8 \\
        \midrule
        ViT & 2 / 647   & 0.88 / 65.2\% & $3\times10^{-3}$ & 0.91 / 63.0\% & $3\times10^{-3}$ & 79 & 35 & 4.2 & 4.2 \\
            & 8 / 1421  & 0.87 / 65.3\% & $3\times10^{-3}$ & 0.98 / 61.6\% & $3\times10^{-3}$ & 130 & 45 & 4.6 & 5.1 \\
            & 16 / 2453 & 0.88 / 64.6\% & $3\times10^{-3}$ & 1.02 / 59.6\% & $10^{-3}$ & 199 & 60 & 5.1 & 5.1 \\
            & 32 / 4517 & 0.87 / 65.1\% & $3\times10^{-3}$ & 1.03 / 59.1\% & $10^{-3}$ & 364 & 85 & 5.4 & 6.6 \\
            & 64 / 8645 & 0.90 / 63.9\% & $3\times10^{-3}$ & 1.15 / 57.1\% & $10^{-3}$ & 384 & 143 & 6.7 & 9.4 \\
        \bottomrule
    \end{tabular}
\end{table}

The source and target tasks are the classes $0$--$4$ and $5$--$9$ of CIFAR-10.
The backbones are a three-layer CNN and a ViT with patch size $4$, width $64$, and four blocks, pre-trained on the source task with first-order optimization and frozen for the target task.
On the target task, a new five-way linear head and a residual adapter
\begin{align} \label{eq:adapter}
    z\mapsto z+W_2\tanh(W_1z+b_1)+b_2
\end{align}
with $W_1\in\mathbb{R}^{r\times64}$ and $W_2\in\mathbb{R}^{64\times r}$, initialized as the identity by $W_2=0$, are trained, which gives $d=129r+389$ trainable parameters.
A function query is the cross-entropy on a minibatch of $128$ images drawn from a fixed subset of $2000$ target training images, shared by the two evaluations of a two-point estimator, with $\nu=10^{-3}$.
\cref{tab:vision_dimension} lists the numbers behind \cref{fig:vision_dimension}, whose panels (c) and (f) show the Hessian norms against $d$.
The pre-trained backbones reach $81.7\%$ (CNN) and $76.1\%$ (ViT) test accuracy on the source task.
For every configuration (model, $r$, method), the step size is chosen by the final training loss of a seed-$0$ pilot run from the grid $\{10^{-4},3\times10^{-4},10^{-3},3\times10^{-3},10^{-2}\}$, and five seeds are then run for $4000$ queries.
The exact Hessian of the training loss on the $2000$-image subset is computed by automatic differentiation at the initial point and at the final ZO-Gauss iterate of seed $0$.

\subsection{Reference Runs} \label{app:vision_reference}

\begin{table}[t]
    \centering
    \setlength{\belowcaptionskip}{6pt}
    \caption{\textbf{Reference runs for the adapter width sweep.} Entries give median training loss / target test accuracy over five seeds at the indicated budgets. ZO-Gauss uses a tuned step size or $h=1/(100H_r)$, where $H_r=\tnorm{\nabla^2 f(x_0)}$ is the Hessian trace norm at initialization. The tuned runs include those of \cref{tab:vision_dimension} and the $r=0$ baseline. Adam uses minibatches of $128$ for $2000$ or $20000$ steps.}
    \label{tab:vision_reference}
    \small
    \setlength{\tabcolsep}{4.5pt}
    \begin{tabular}{@{}llrrrrr@{}}
        \toprule
        & & ZO-Gauss (tuned $h$) & \multicolumn{2}{c}{ZO-Gauss, $h=1/(100H_r)$} & \multicolumn{2}{c}{Adam} \\
        \cmidrule(lr){3-3}\cmidrule(lr){4-5}\cmidrule(lr){6-7}
        Model & $r$ / $d$ & $4000$ queries & $4000$ queries & $40000$ queries & $2000$ steps & $20000$ steps \\
        \midrule
        CNN & 0 / 389 & 0.88 / 64.5\% & -- & -- & 0.66 / 71.7\% & 0.64 / 71.2\% \\
            & 2 / 647 & 0.86 / 65.6\% & 1.38 / 44.6\% & 0.92 / 63.4\% & 0.63 / 71.5\% & 0.57 / 70.3\% \\
            & 8 / 1421 & 0.90 / 64.4\% & 1.92 / 24.0\% & 1.07 / 55.4\% & 0.51 / 69.2\% & 0.39 / 65.9\% \\
            & 16 / 2453 & 0.91 / 63.7\% & 1.82 / 25.6\% & 1.07 / 56.2\% & 0.41 / 67.3\% & 0.16 / 63.1\% \\
            & 32 / 4517 & 0.91 / 64.2\% & 1.86 / 31.0\% & 1.08 / 56.5\% & 0.18 / 65.9\% & 0.00 / 64.1\% \\
            & 64 / 8645 & 0.89 / 65.1\% & 2.25 / 21.2\% & 1.24 / 47.1\% & 0.06 / 66.3\% & 0.00 / 65.7\% \\
        \midrule
        ViT & 0 / 389 & 0.88 / 64.8\% & -- & -- & 0.72 / 69.2\% & 0.71 / 68.8\% \\
            & 2 / 647 & 0.88 / 65.2\% & 1.37 / 39.3\% & 0.94 / 62.4\% & 0.65 / 65.8\% & 0.62 / 64.9\% \\
            & 8 / 1421 & 0.87 / 65.3\% & 1.52 / 35.6\% & 0.99 / 60.7\% & 0.45 / 62.3\% & 0.30 / 59.1\% \\
            & 16 / 2453 & 0.88 / 64.6\% & 1.67 / 26.4\% & 1.05 / 57.6\% & 0.20 / 60.6\% & 0.02 / 59.0\% \\
            & 32 / 4517 & 0.87 / 65.1\% & 1.64 / 27.5\% & 1.13 / 52.8\% & 0.00 / 61.7\% & 0.00 / 60.4\% \\
            & 64 / 8645 & 0.90 / 63.9\% & 1.80 / 22.8\% & 1.13 / 53.2\% & 0.00 / 64.2\% & 0.00 / 63.3\% \\
        \bottomrule
    \end{tabular}
\end{table}

\begin{figure}[t]
    \centering
    \includegraphics[width=0.75\linewidth]{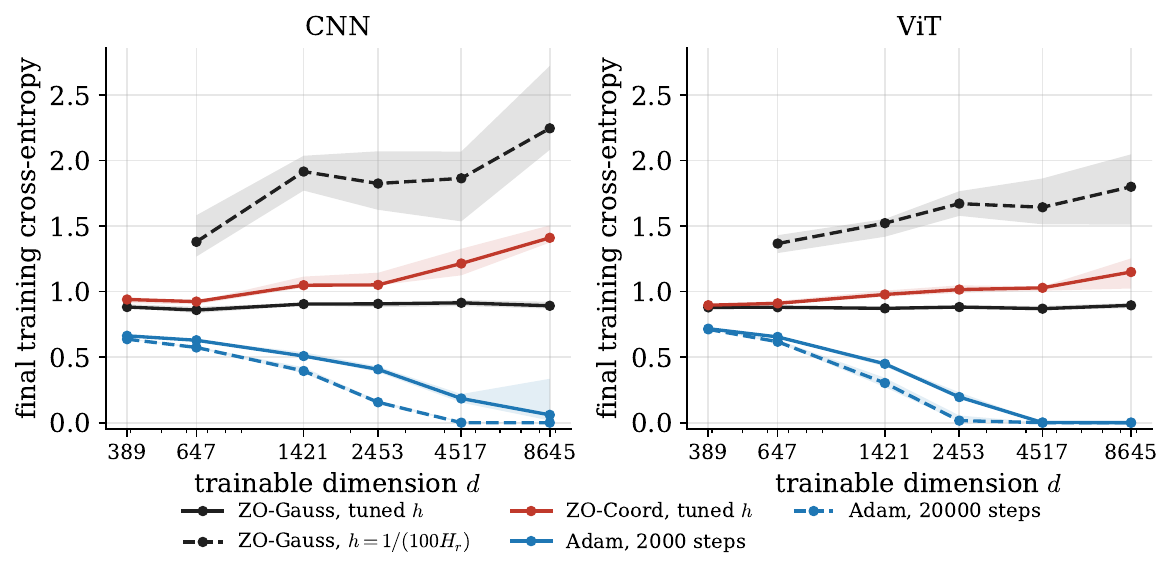}
    \caption{\textbf{Reference runs for the adapter width sweep.} Median final training cross-entropy over five seeds against $d$, with $10$th to $90$th percentile bands. The figure shows the runs of \cref{tab:vision_reference} other than the $40000$-query runs, together with ZO-Coord with a tuned step size. The zeroth-order curves show results after $4000$ queries, and $d=389$ corresponds to $r=0$.}
    \label{fig:vision_reference}
\end{figure}

\cref{tab:vision_reference,fig:vision_reference} report three reference runs with the protocol of \cref{app:vision_setup}.
First, with $r=0$ ($d=389$), in which the adapter reduces to a bias on the features, ZO-Gauss reaches $0.88$ / $64.5\%$ on the CNN and $0.88$ / $64.8\%$ on the ViT.
These values are close to those it reaches for every $r$.
Second, Adam on the same parameterization, with the learning rate chosen from the same grid by the same pilot procedure, is run for $2000$ steps (the same number of minibatch updates as ZO-Gauss with $4000$ function queries) and for $20000$ steps.
It lowers the training loss monotonically in $r$ and reaches zero on the $2000$ training images for $r\ge32$ (after $20000$ steps for the CNN), while its test accuracy does not improve with $r$.
Third, we compare the tuned step size with $h=1/(100H_r)$.
This choice uses the numerical factor in \cref{thm:stationary_convergence} and substitutes the Hessian trace norm at the seed-$0$ initial point for the global bound $H$.
The tuned step sizes range from about $24$ to $128$ times this reference value.
After $4000$ queries, runs with tuned step sizes have lower median training loss and higher median test accuracy than runs with $h=1/(100H_r)$ for both models at every nonzero width.
This suggests that the sufficient step-size bound may be conservative over this budget.

\subsection{Starting from the Head-Only Optimum} \label{app:vision_lpft}

\begin{figure}[t]
    \centering
    \includegraphics[width=0.85\linewidth]{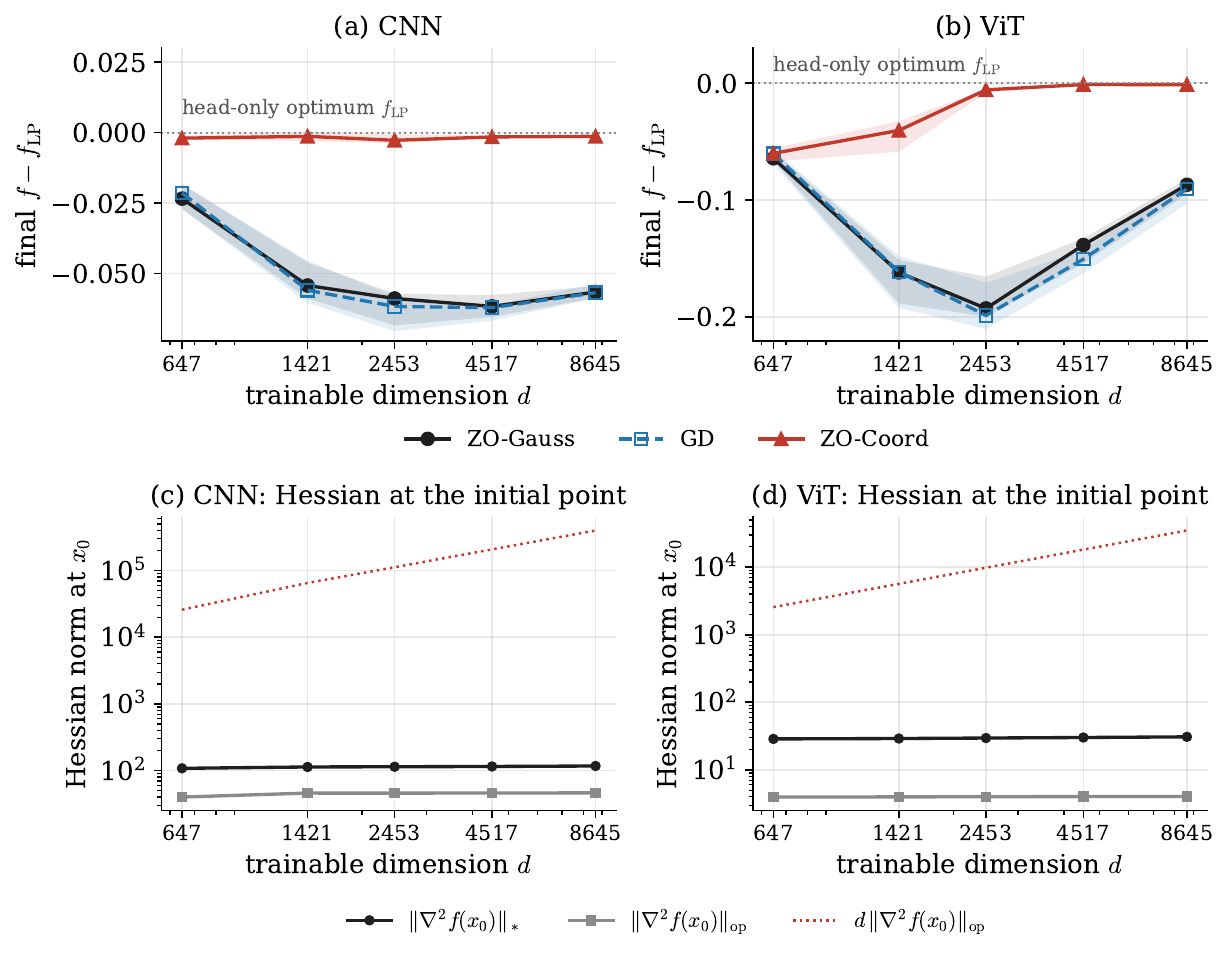}
    \caption{\textbf{Adapter width sweep started from the head-only optimum.} (a, b) Final training cross-entropy minus its minimum $f_{\mathrm{LP}}$ over the head-only model, after $20000$ updates per method (medians over five seeds with $10$th to $90$th percentile bands) for ZO-Gauss, gradient descent (GD) with the same step size, and ZO-Coord. (c, d) Hessian norms at the initial point.}
    \label{fig:vision_lpft}
\end{figure}

In this subsection, we test whether the added dimensions help ZO-Gauss lower the loss below the minimum $f_{\mathrm{LP}}$ of the training loss of the head-only model, which is convex since this model is a multinomial logistic regression on the frozen features.
We set the head to the minimizer of this loss, computed by L-BFGS, and the adapter to the identity by $W_2=0$ in \eqref{eq:adapter}.
Then $f(x_0)=f_{\mathrm{LP}}$ for every $r$.
The adapter output is multiplied by $1/\sqrt r$, as in rank-stabilized LoRA \citep{kalajdzievski2023rank}, which keeps the trace norm at $x_0$ between $108$ and $117$ on the CNN and between $28.7$ and $30.8$ on the ViT.
All methods use the full training loss on the $2000$ images and run for $20000$ updates with five seeds. Each run uses $40000$ function queries for ZO-Gauss and ZO-Coord or $20000$ gradient evaluations for GD.
ZO-Gauss and GD use the same step size for every $r$, $5\times10^{-3}$ on the CNN and $2\times10^{-2}$ on the ViT, which is the largest value tried at which the loss of ZO-Gauss decreases monotonically for every $r$ and seed.
ZO-Coord uses the value tried with the lowest final loss for seed $0$, lowered while another seed diverges.
This gives $5\times10^{-4}$ for $r\le16$ and $2\times10^{-4}$ for $r\ge32$ on the CNN, and $2\times10^{-2}$, $10^{-2}$, $5\times10^{-3}$, $2\times10^{-3}$, and $2\times10^{-3}$ for $r=2,8,16,32,64$ on the ViT.
In \cref{fig:vision_lpft}, ZO-Gauss lowers the loss below $f_{\mathrm{LP}}$ for every $d$, by about as much as GD with the same step size, whereas ZO-Coord hardly lowers it for large $d$.
The test accuracy of ZO-Gauss stays within two percentage points of that of the head-only optimum, $71.3\%$ (CNN) and $68.7\%$ (ViT).

\end{document}